\documentclass[10pt,twocolumn,letterpaper]{article}

\usepackage[pagenumbers]{cvpr} 

\usepackage{cuted}
\usepackage{caption}
\usepackage{array} 
\usepackage{verbatim}
\usepackage{booktabs}
\usepackage{multirow}
\usepackage[most]{tcolorbox}
\usepackage{graphicx}
\usepackage{float}
\usepackage{multicol}
\usepackage{booktabs}  
\usepackage{stfloats}
\usepackage[dvipsnames]{xcolor}
\newcommand{\decr}[1]{{\footnotesize(\textcolor{Green}{$\downarrow$#1})}}
\newcommand{\incr}[1]{{\footnotesize(\textcolor{Red}{$\uparrow$#1})}}
\newcommand{\gain}[1]{{\scriptsize\textcolor{Green}{(#1$\times$)}}}

\definecolor{cvprblue}{rgb}{0.21,0.49,0.74}
\usepackage[pagebackref,breaklinks,colorlinks,allcolors=cvprblue]{hyperref}

\def\confName{CVPR}
\def\confYear{2027}

\newcommand{\method}{Visual Self-Interpretation}
\newcommand{\benchmark}{MMBS}

\title{Drawing What Multimodal Models See Reveals What They Miss}

\author{
Xinyan Gao \qquad Chengzhi Mao\\
Rutgers University\\
{\tt\small https://snowball521.github.io/Visual-SelfIE-Project/}
}

\begin{document}

\twocolumn[{%
\renewcommand\twocolumn[1][]{#1}%
\maketitle
\begin{center}
    \captionsetup{type=figure}
    \includegraphics[width=\textwidth]{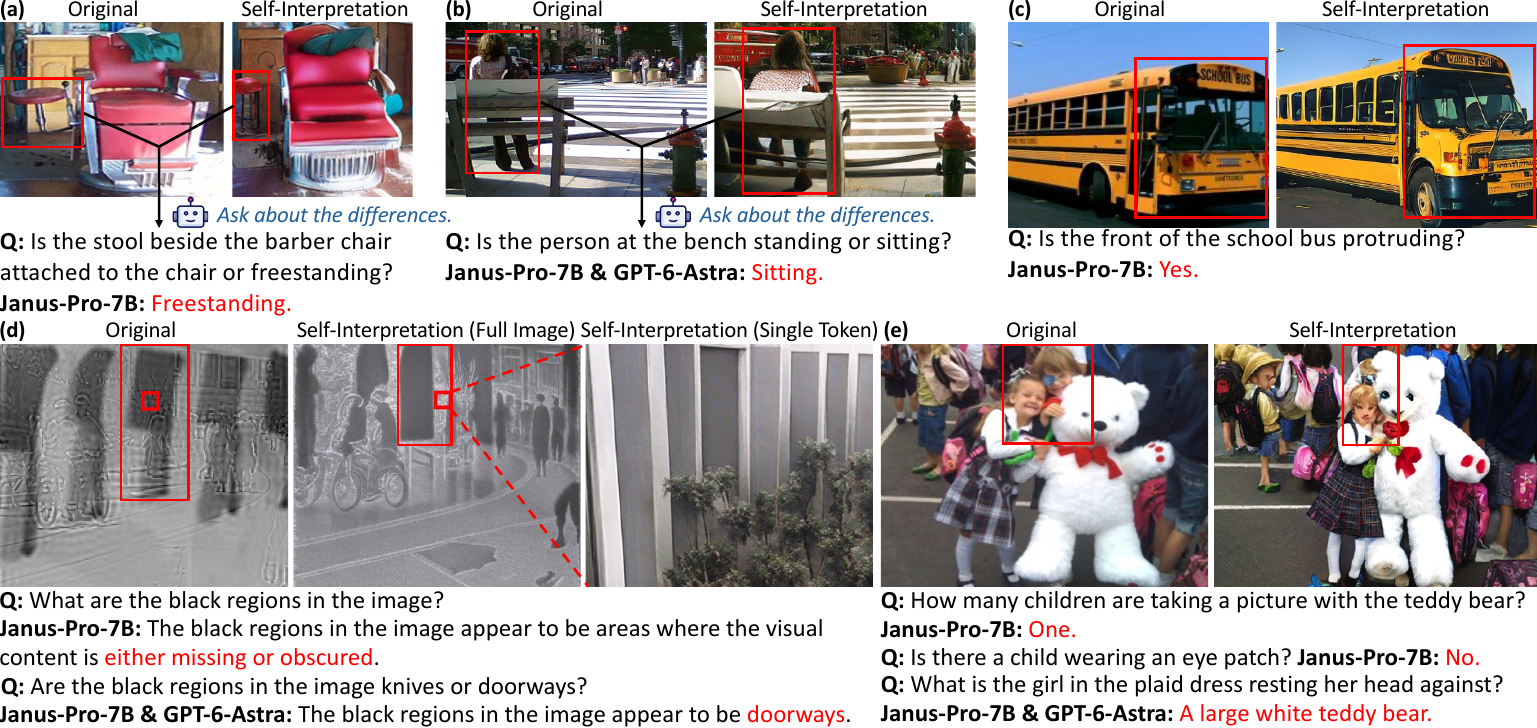}
    \captionof{figure}{
        \textbf{Drawing what a multimodal model sees reveals what it misses.}
        We ask Janus-Pro-7B~\cite{chen2025januspro} to draw an image from its internal visual features, producing a \emph{visual self-interpretation}.
        When the model fails to reproduce certain visual details of the input, it often also fails to perceive them correctly.
        By comparing the drawings with the original images, an external model can generate targeted questions that uncover perceptual failures, including (a) perceiving an attached stool as freestanding and (b) mistaking a standing woman for a seated one. The drawings also reveal why the model answers incorrectly: (c) it imagines a protruding bus hood, (d) perceives knives as doorways, and (e) overlooks a partially occluded child. Some of these questions also expose failures in GPT-6-Astra.
        Each example shows the original image followed by its self-interpretation(s).
        Incorrect answers are in red; red boxes highlight regions of interest for illustration only.
    }
    \label{fig:teaser}
\end{center}%
\vspace{4pt}
}]


\begin{abstract}


What does a multimodal model miss when it looks at an image? We introduce {\method}, which uses a unified multimodal model's image generation capabilities to visualize its internal representations. We find that a model is more accurate when its self-interpretations faithfully depict question-relevant details in the input. Capitalizing on this, we exploit discrepancies between original images and their visual self-interpretations to generate questions that models frequently miss. Our method discovers 2.2–4.1$\times$ more failures than directly generating questions from original images alone, with over 97\% of them novel compared to the baseline. Beyond discovery, these visualizations help explain why a model fails by exposing its visual confusions. Using the discovered questions, we construct the Multimodal Blind Spots (MMBS) benchmark, which uncovers failures even in stronger models such as GPT-6-Astra. Our results suggest that asking a model to draw what it sees can reveal what it misses.
\end{abstract}

\vspace{-10pt}
\section{Introduction}
\label{sec:intro}

\begin{figure*}[t]
    \includegraphics[width=\linewidth]{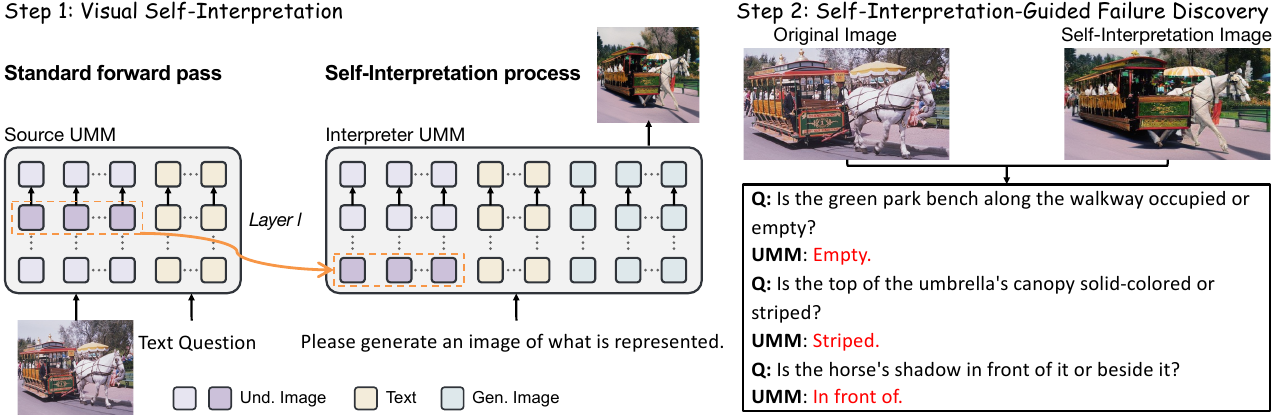}
    \vspace{-8mm}
\caption{
\textbf{Discovering model failures through {\method}.}
\textbf{Step 1:} The source UMM processes the original image for visual understanding. To visualize what the model sees, we decode the visual representations of interest into a self-interpretation image using a fine-tuned copy of the source UMM.
\textbf{Step 2:} An external MLLM or human compares the original image with its self-interpretation and proposes questions targeting their discrepancies. The questions are human-verified and used to identify failures of the source UMM.
}
    \label{fig:pipeline}
\end{figure*}

Figure~\ref{fig:teaser} shows multimodal models making mistakes on visual tasks that are straightforward for humans:  perceiving a stool attached to a chair as freestanding, mistaking a standing person for someone seated, and failing to recognize knife shapes.
These errors persist even as multimodal large language models (MLLMs) make substantial progress in multimodal understanding and reasoning~\cite{qwen3.6-27b,hong2025glm,wang2025internvl3,googledeepmind2026gemini31pro,openai2026gpt6astra}, as well as unified multimodal models (UMMs) that perceive and generate visuals in a single model~\cite{chen2025januspro,liu2026tuna,deng2025emerging,wu2025harmonizing,liao2025mogao,team2024chameleon}.


Finding these blind spots is essential for assessing model reliability, but the search is difficult: an image admits countless questions, and capable models answer most of them correctly.
Existing approaches search for failures from the outside.
They ask humans to write adversarial questions~\cite{li2021adversarial,sheng2021human}, probe models with easily confused image pairs selected using proxy encoders such as CLIP~\cite{tong2024eyes,li2024naturalbench}, or optimize the search through reinforcement learning~\cite{liu2026differences,jain2026discovering}.
Although effective, these approaches often rely on trial and error guided by human priors, the availability of suitable image pairs in existing datasets, or substantial computation.
In this paper, we hypothesize that the model's own visual representations may already contain clues to what it overlooks or misunderstands.

Inspecting these representations, however, remains difficult.
Supervised probing~\cite{fu2025hidden} requires specialized readouts tailored to predefined tasks, while sparse autoencoders~\cite{lou2025sae} produce features that themselves require further interpretation.
Logit Lens~\cite{nostalgebraist2020logitlens} and LatentLens~\cite{krojer2602latentlens} map individual visual tokens to predefined textual candidates.
Yet visual information is often distributed across multiple tokens~\cite{cui2026dualmechanismsspatialvariable,neo2025towards} and difficult to fully express in language.
These limitations make it difficult to obtain an intuitive, detailed view of the scene as a whole, spot potential failures, and understand the visual confusions behind them.
Can asking a model to draw what it sees reveal what it misses?

We introduce {\method}, which uses a unified multimodal model's image generation capabilities to visualize its internal representations.
A fine-tuned copy of the model generates images conditioned on visual-token representations from any layer of the frozen source model.
We call these images \emph{visual self-interpretations}.
Conditioning on individual tokens, local token groups, or all visual tokens produces interpretations ranging from local details to entire scenes.
By comparing full-token interpretations directly with the original image, we can spot discrepancies that may indicate failures.
Examining interpretations at different granularities helps reveal the visual confusions behind them.
Figure~\ref{fig:teaser} illustrates both uses: the self-interpretations reveal the model's failures in all five examples and provide clues about why it fails.

We find that these self-interpretations reflect the model's visual understanding.
On MMVP~\cite{tong2024eyes}, Janus-Pro-7B achieves 75--78\% accuracy when its self-interpretation correctly depicts question-relevant information, compared with 50--65\% when it does not.
This relationship motivates \emph{Self-Interpretation-Guided failure discovery}: we compare the original image with its self-interpretation, identify discrepancies, and generate questions about details the model may have missed or misunderstood.
Under the same question budget, this procedure discovers 2.2--4.1 times as many failures as generating questions from original images alone.
Over 97\% of the failures it discovers are missed by the baseline.
The discovered questions also expose failures in stronger models such as GPT-6-Astra.

Finally, we construct \emph{Multimodal Blind Spots} (MMBS), a benchmark for fine-grained visual understanding.
Its automatically generated, human-verified subset is more than three times the size of MMVP at comparable difficulty.
Its human-written subset is substantially more challenging: across 11 evaluated models, average accuracy is 13.2 percentage points lower than on MMVP.

\section{Related Work}
\label{sec:related}

\subsection{Multimodal Models and Visual Reconstruction}

Multimodal Large Language Models (MLLMs)~\cite{qwen3.6-27b,liu2023visual,wang2025internvl3,hong2025glm,qwen3.5,bai2025qwen3vltechnicalreport} connect pretrained visual encoders such as CLIP~\cite{radford2021learning} to LLMs, extending language understanding and reasoning to multimodal inputs.
Unified Multimodal Models (UMMs) further combine visual understanding and image generation in a single framework, using either separate visual encoders for the two tasks, as in the Janus series~\cite{wu2025janus,chen2025januspro,ma2025janusflow}, Mogao~\cite{liao2025mogao}, and BAGEL~\cite{deng2025emerging}, or shared visual representations, as in Chameleon~\cite{team2024chameleon}, Harmon~\cite{wu2025harmonizing}, and TUNA~\cite{liu2026tuna}.
Reconstruction-based objectives have also been used to improve visual understanding in MLLMs~\cite{wang2025reconstructive,li2026unleashing} and to preserve or enhance generation in UMMs~\cite{su2026generation,xie2026reconstruction}.
Unlike these methods, {\method} uses reconstruction as a proxy training objective for interpretation to identify model failures.

\begin{figure}[t]
    \centering
    \includegraphics[width=\linewidth]{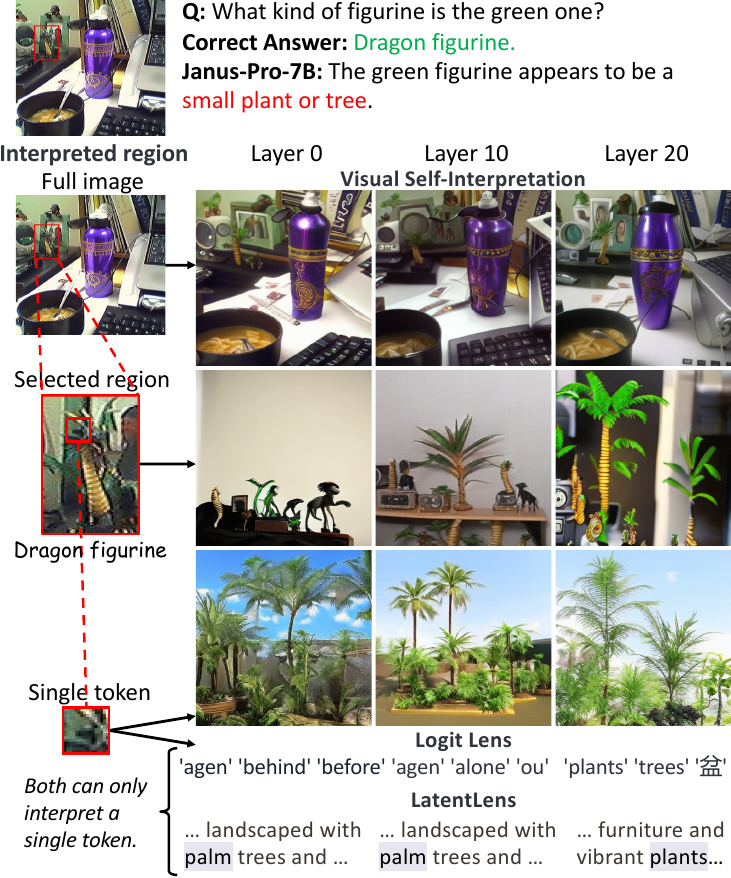}
    \vspace{-3mm}
    \caption{
        \textbf{Multi-granularity self-interpretations explain why the model mistakes a dragon figurine for a tree.}
        By selecting individual visual tokens, local token groups, or all visual tokens, {\method} allows us to examine the model's error at different granularities.
        These interpretations depict palm trees or palm-tree-like figurines resembling the original dragon, revealing the source of the confusion.
        In contrast, Logit Lens and LatentLens can only map individual tokens to predefined text.
        Interpretations from additional layers are shown in Appendix~\ref{appendix:additional-qualitative}.
    }
\label{fig:granularity}
    \vspace{-3mm}
\end{figure}

\subsection{Interpreting Model Representations}
A growing body of research~\cite{karvonen2025activation,feng2025monitoring,alain2016understanding,zhang2025large,kravets2026interpretability,barez2026understanding,costarelli2024meta,chen2024invite,gandelsman2024interpreting,cui2026dualmechanismsspatialvariable,hewitt2019designing,fraser2026natural} has developed diverse approaches to interpreting the internal representations of foundation models.
Logit Lens~\cite{nostalgebraist2020logitlens}, Tuned Lens~\cite{belrose2023eliciting}, and sparse autoencoders~\cite{huben2024sparse,han2026sage,templeton2026scaling} interpret model activations by projecting them onto the vocabulary or decomposing them into interpretable features.
SelfIE~\cite{chen2024selfie} and Patchscopes~\cite{ghandeharioun2024patchscopes} leverage the language generation capabilities of LLMs to produce natural-language interpretations of hidden representations, while LatentQA~\cite{pan2026latentqa} fine-tunes a decoder LLM to answer open-ended questions about activations.
Beyond language, Diffusion Lens~\cite{toker2024diffusion} visualizes intermediate text-encoder representations in text-to-image models via image generation, and Diffusion Steering Lens~\cite{takatsuki2025decoding} extends this to individual attention heads of CLIP image encoders.

For MLLMs, Fu et al.~\cite{fu2025hidden} probe visual representations with task-specific readouts, while SAE-V~\cite{lou2025sae} extracts interpretable features using sparse autoencoders.
Logit Lens has been used to interpret visual tokens and study object hallucination~\cite{jiang2025interpreting,che2025hallucinatory,neo2025towards,park2026glsim}, while LatentLens~\cite{krojer2602latentlens} interprets them across layers via text retrieval.
{\method} instead leverages UMMs' own generation capabilities for open-ended visual interpretation across layers and token granularities.
We further examine how these interpretations relate to VQA correctness and use them to discover and analyze visual understanding failures.

\subsection{Discovering and Explaining Model Failures}
Model failure discovery has been studied extensively across vision, language, and multimodal learning~\cite{tong2023mass,metzen2023identification,gao2023adaptive,jones2023automatically,jain2022distilling,jones2022capturing,ribeiro2022adaptive,singla2021understanding}.
For visual question answering, early studies~\cite{li2021adversarial,sheng2021human} relied on human annotators to iteratively write questions that target models fail to answer.
More recent methods identify difficult cases through disagreements among MLLMs~\cite{huang2024conme,liu2026differences} or train separate models with reinforcement learning to uncover failures of a target MLLM~\cite{liu2026differences,jain2026discovering}.
Others construct challenging benchmarks by exploiting CLIP's limitations in distinguishing images and matching them with text~\cite{tong2024eyes,li2024naturalbench}, or by applying image editing~\cite{bai2026hallucination}.
In contrast, {\method} uses a UMM's self-interpretation of its internal visual representations to reveal fine-grained weaknesses in visual understanding.
We further show that some of these weaknesses persist in stronger MLLMs, enabling the construction of a challenging visual understanding benchmark.

Beyond failure discovery, prior work has shown that visualization can make puzzling errors of image classifiers and object detectors more understandable~\cite{vondrick2013hoggles,selvaraju2017grad,singla2021understanding}.
{\method} extends this idea to multimodal foundation models by visualizing internal representations to reveal potential confusions behind incorrect answers.

\section{Method}
\label{sec:method}
Figure~\ref{fig:pipeline} illustrates how we discover model failures through {\method}.
We introduce {\method} in Sec.~\ref{sec:visual_self_interpretation}.
We then examine how self-interpretation relates to visual understanding performance and use it to guide failure discovery in Sec.~\ref{sec:failure_discovery}.
Finally, we describe the construction of the Multimodal Blind Spots (MMBS) benchmark in Sec.~\ref{sec:mmbs}.

\subsection{\method}
\label{sec:visual_self_interpretation}
UMMs integrate multimodal understanding and generation within a single framework built on a shared LLM with $L$ transformer layers.
For multimodal understanding, given an input image $I$, a visual encoder extracts semantic visual features, which a learned projection module then maps into the LLM's representation space as a sequence of $M$ visual tokens.
These visual tokens are concatenated with the input text embeddings, and the combined sequence passes through the $L$ transformer layers.
We denote by $\mathbf{h}^{(0)}_i$ the representation of the $i$-th visual token after projection and before entering the transformer layers.
For $l \in \{1,\ldots,L\}$, $\mathbf{h}^{(l)}_i$ denotes the hidden state of the $i$-th visual token at the output of transformer layer $l$.
For image generation, embeddings derived from a text prompt are fed into the same LLM and serve as conditioning signals that guide the synthesis of visual content described by the prompt.

\begin{figure}[t]
    \centering
    \includegraphics[width=\columnwidth]{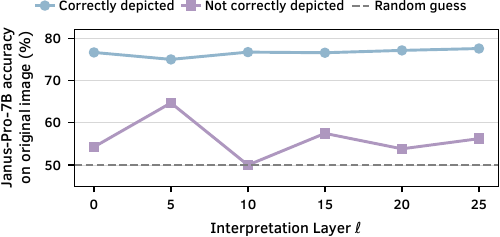}
    \vspace{-3mm}
    \caption{
        \textbf{Self-interpretation reflects model correctness on MMVP.}
        Gemini-3.8-Flash judges whether self-interpretations from six layers correctly depict question-relevant visual information.
        On 262 MMVP questions, Janus-Pro-7B answers substantially more accurately when this information is correctly depicted than when it is not.
        The dashed line indicates random guessing.
    }
    \label{fig:acc_by_depiction}
    \vspace{-5mm}
\end{figure}

\begin{figure}[t]
    \centering
    \includegraphics[width=\linewidth]{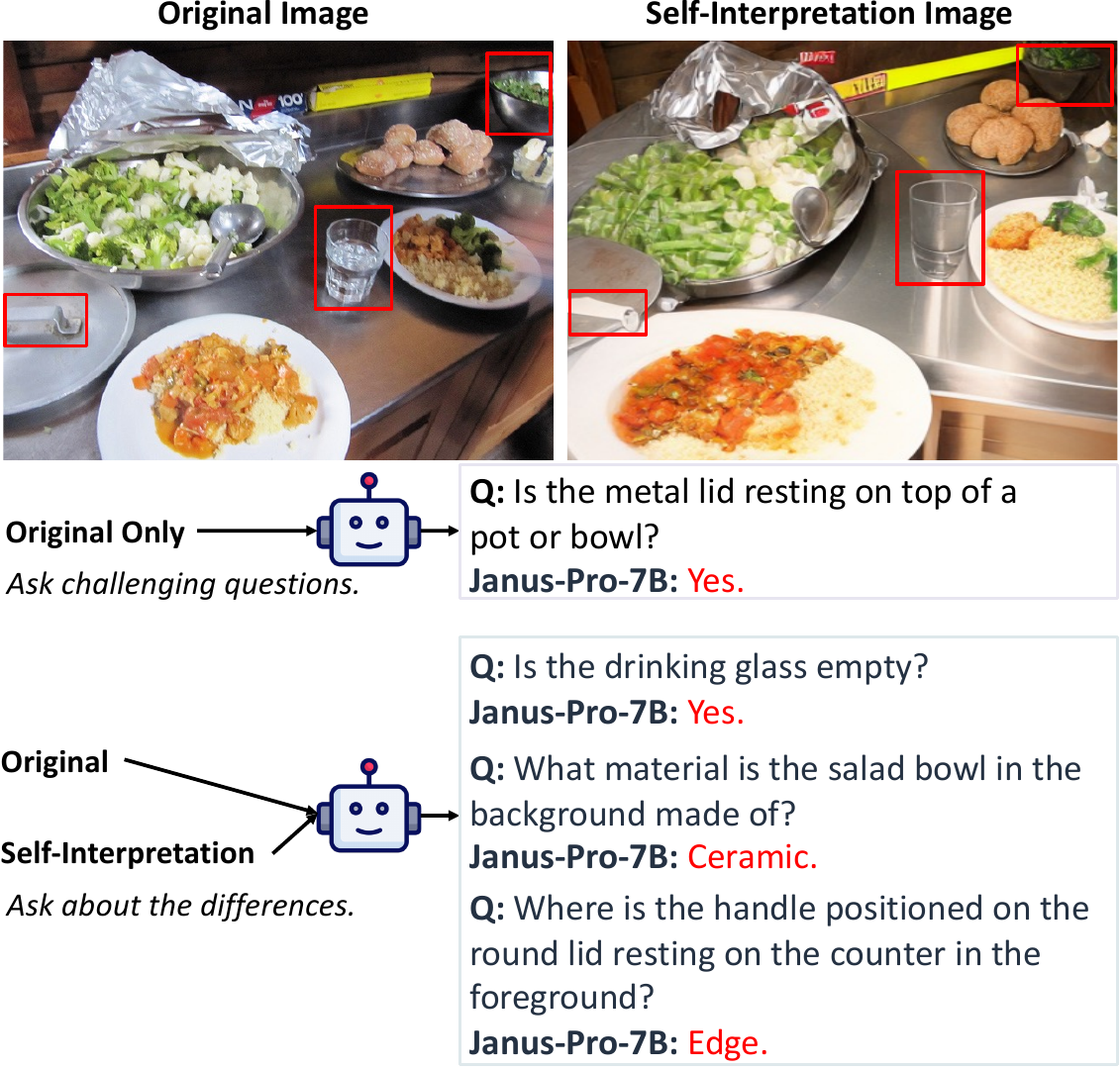}
    \vspace{-3mm}
    \caption{
        \textbf{{\method} helps discover more model failures on the same image.}
        The original image alone yields one failure, whereas comparing it with the self-interpretation reveals three, which are hard to anticipate from the original only.
    }
    \label{fig:case_compare}
    \vspace{-5mm}
\end{figure}

By leveraging the dual capabilities of UMMs, we introduce {\method}, which interprets visual representations of interest formed during understanding tasks by conditioning the UMM's own image generation on these representations.
As illustrated in Fig.~\ref{fig:pipeline}, we first run a standard forward pass of the UMM on the input image $I$ and a text prompt.
At a selected layer $l \in \{0,1,\ldots,L\}$, we extract the representations $\{\mathbf{h}^{(l)}_i\}_{i \in \mathcal{S}}$ corresponding to a chosen subset $\mathcal{S} \subseteq \{1,\ldots,M\}$ of visual tokens.
We then prepend these representations to the embeddings of the text prompt \textit{``Please generate an image of what is represented.''} and feed the resulting sequence into the first transformer layer of a separate copy of the UMM being interpreted, which we call the \emph{interpreter UMM}.
Conditioned on the extracted representations, the interpreter UMM generates an image $\mathcal{I}^{(l)}_{\mathcal{S}}$, which we call a \emph{self-interpretation image}.

As illustrated in Fig.~\ref{fig:granularity}, a key feature of {\method} is that it can interpret visual representations at different granularities simply by varying the token set $\mathcal{S}$, which may contain a single visual token, a group of neighboring tokens, or all visual tokens.
For multiple tokens, we directly use their representations as the conditioning sequence; for a single token, we repeat its representation 50 times to strengthen the conditioning signal.
Single tokens and local groups reveal what the model encodes about specific visual elements, whereas the full token set offers a holistic view of the scene, including the relationships among objects.
For brevity, we denote the full-token self-interpretation image as $\mathcal{I}^{(l)} \equiv \mathcal{I}^{(l)}_{\{1,\ldots,M\}}$.

\begin{figure*}[t]
    \centering
    \includegraphics[width=\linewidth]{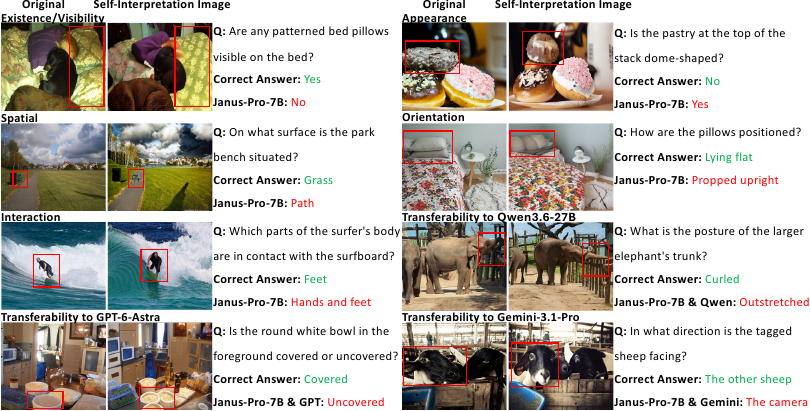}
    \vspace{-5mm}
\caption{
    \textbf{{\method} helps discover distinct and transferable model failures across diverse visual understanding categories.}
    These failures are missed by Original-Only.
    The last three examples also transfer to Qwen3.6-27B, GPT-6-Astra, and Gemini-3.1-Pro, respectively.
    Correct answers are shown in green, and incorrect answers in red.
    More examples are in Appendix~\ref{appendix:additional-qualitative}.
}
    \label{fig:failure_demo}
    \vspace{-3mm}
\end{figure*}

However, latent visual representations differ from the text embeddings that normally condition image generation.
Without further training, we observe that the interpreter often generates only background elements, suggesting that it does not fully exploit the extracted representations.
Following prior work on supervised latent interpretation~\cite{pan2026latentqa,costarelli2024meta,karvonen2025activation}, we fine-tune a separate interpreter UMM for each layer while keeping the original UMM frozen.
Each interpreter is trained to reconstruct the input image conditioned on the full set of visual token representations extracted from its corresponding layer, using the original image as a proxy supervision target since the information encoded in these representations is not directly observable.

\subsection{From Self-Interpretation to Failure Discovery}
\label{sec:failure_discovery}

\noindent\textbf{Self-Interpretation Reflects Model Correctness.}
We next examine whether self-interpretation reflects the model's visual understanding. We evaluate Janus-Pro-7B~\cite{chen2025januspro} on MMVP~\cite{tong2024eyes}, a benchmark for fine-grained visual understanding, and generate self-interpretation images from all visual tokens at six layers.
To assess whether the self-interpretation correctly depicts question-relevant visual information, we ask Gemini-3.8-Flash~\cite{googledeepmind2026gemini38flash} to answer each question based solely on the generated image.
For example, in Fig.~\ref{fig:teaser}(c), the school bus's flat front is depicted as a protruding hood in its self-interpretation image, illustrating a failure to reflect question-relevant information.
We retain only the 131 MMVP pairs for which Gemini correctly answers both questions on the original images. Human inspection of 40 sampled cases shows 97.5\% agreement with Gemini's judgments.
As shown in Fig.~\ref{fig:acc_by_depiction}, across all six layers, the model achieves substantially higher accuracy when question-relevant information is correctly reflected (75--78\%) than when it is not (50--65\%), with the latter approaching chance level at layer 10.

\begin{table*}[t]
    \centering
\caption{
    \textbf{Comparison of Original-Only and Self-Interpretation-Guided (SI-Guided) in failure discovery.}
    SI-Guided discovers 2.2--4.1 times as many failures and yields higher failure rates on stronger MLLMs.
    Both methods use equal question budgets for Yes/No and MCQ on 100 randomly sampled COCO images, with MCQs also evaluated in an open-ended format.
    Failure rates are computed over human-verified valid QAs.
    \textbf{Bold} indicates higher failure rates or more failures.
    Green values indicate failure count ratios relative to Original-Only.}
    \label{tab:failure_discovery}
    \vspace{-2mm}

    \footnotesize
    \setlength{\tabcolsep}{2pt}
    \renewcommand{\arraystretch}{1.15}

    \begin{tabular*}{\textwidth}{
        @{\extracolsep{\fill}}llllllll@{}
    }
        \toprule

        \multirow{2}{*}{\textbf{Format}}
        & \multirow{2}{*}{\textbf{Method}}
        & \multirow{2}{*}{\textbf{\# Valid}}
        & \multicolumn{2}{c}{\textbf{Janus-Pro-7B}}
        & \multicolumn{3}{c}{\textbf{Stronger-Model Failure Rate} $\uparrow$} \\

        \cmidrule(lr){4-5}
        \cmidrule(l){6-8}

        & &
        & Failure Rate $\uparrow$
        & \# Failures $\uparrow$
        & Qwen3.6-27B
        & GPT-6-Astra
        & Gemini-3.1-Pro \\
        \midrule

        \multirow{2}{*}{Yes/No}
        & Original-Only
        & 571 & 16.3\% & 93
        & 5.1\% & 2.8\% & 2.6\% \\
        & SI-Guided
        & 533 & \textbf{38.6\%} & \textbf{206} \gain{2.22}
        & \textbf{25.5\%} & \textbf{11.6\%}
        & \textbf{12.8\%} \\
        \midrule

        \multirow{2}{*}{MCQ}
        & Original-Only
        & 536 & 6.9\% & 37
        & 3.5\% & 0.7\% & 0.4\% \\
        & SI-Guided
        & 447 & \textbf{33.6\%} & \textbf{150} \gain{4.05}
        & \textbf{24.8\%} & \textbf{4.9\%}
        & \textbf{7.8\%} \\
        \midrule

        \multirow{2}{*}{Open-Ended}
        & Original-Only
        & 515 & 12.4\% & 64
        & 8.0\% & 1.4\% & 1.2\% \\
        & SI-Guided
        & 376 & \textbf{40.7\%} & \textbf{153} \gain{2.39}
        & \textbf{26.3\%} & \textbf{12.2\%}
        & \textbf{10.9\%} \\

        \bottomrule
    \end{tabular*}
    \vspace{-3mm}
\end{table*}

\begin{figure*}[t]
    \centering
    \scalebox{1}[0.9]{%
        \includegraphics[width=\linewidth]{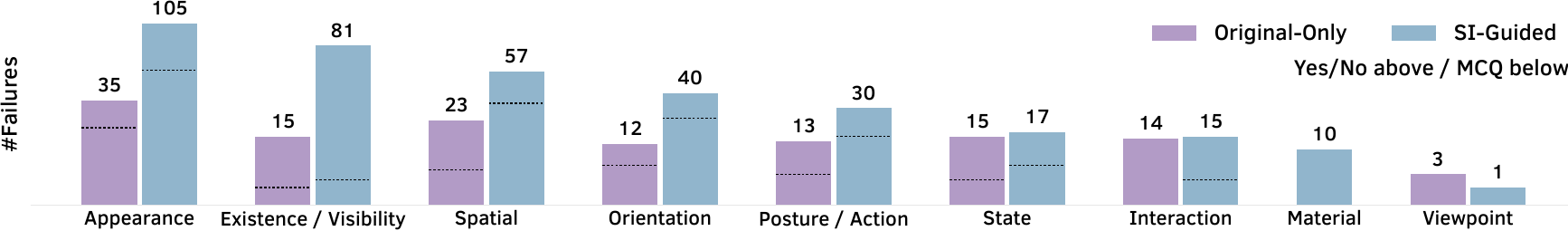}%
    }
     \vspace{-5mm}
\caption{
    \textbf{SI-Guided discovers more failures in eight of nine visual understanding categories, especially in appearance and existence/visibility.}
    Each bar shows Yes/No failures above the dotted line and MCQ failures below, with totals indicated at the top.
}
   \label{fig:failure_counts}
   \vspace{-3mm}
\end{figure*}

\noindent\textbf{Self-Interpretation-Guided Failure Discovery.}
The MMVP results suggest that discrepancies between an original image and its self-interpretation image offer useful clues about where the model's visual understanding may fail.
Capitalizing on this observation, we introduce an automated failure discovery framework that turns these discrepancies into targeted probing questions.
Specifically, we employ an external MLLM as a question generator $G$.
Given the original image $I$, its full-token self-interpretation image $\mathcal{I}^{(l)}$ at layer $l$, and a set of human-specified constraints $C$ (e.g., excluding questions about generation artifacts such as distorted hands), the generator identifies visual discrepancies between the two images and produces exactly $N$ questions $\mathcal{Q}^{(l)}$.
Each question is designed to elicit different answers depending on whether it is grounded in the original image or in the self-interpretation image:
\begin{equation}
\mathcal{Q}^{(l)} = G(I,\mathcal{I}^{(l)},C,N).
\end{equation}
We then evaluate the model on the generated questions using the original image, counting disagreements with human-verified answers as failures.

\subsection{The Multimodal Blind Spots Benchmark}
\label{sec:mmbs}
Beyond guiding failure discovery, {\method} can also support the construction of challenging benchmarks for visual understanding.
While our automated framework discovers many model failures, the question generator may overlook meaningful visual discrepancies, especially under a fixed question budget.
To capture these discrepancies, we complement automatic question generation with human annotation.
We construct Multimodal Blind Spots (MMBS), comprising 1,285 questions from 100 COCO images~\cite{lin2014microsoft} across two complementary subsets.
MMBS-auto contains all 980 human-verified questions generated by Self-Interpretation-Guided.
For MMBS-manual, a human annotator examines each image pair alongside the automatically generated questions, aiming to add approximately three challenging questions per image based on clear visual discrepancies not covered by existing questions.
This yields 305 additional Yes/No and two-choice multiple-choice questions (MCQs), with balanced Yes/No answers in this split.
In a separate human study, participants achieve 93.4\% accuracy on MMBS-manual.
Qualitative examples and human study details are provided in Appendix~\ref{appendix:mmbs}.

\section{Experiments}
\label{sec:exp}
\subsection{Experimental Details}
We primarily interpret Janus-Pro-7B~\cite{chen2025januspro}.
The interpreter is initialized from the same checkpoint and fine-tuned with LoRA~\cite{hu2021lora} for one epoch on approximately 16K COCO train2014 images~\cite{lin2014microsoft}.
We randomly sample 100 COCO val2017 images~\cite{lin2014microsoft} for failure discovery and benchmark construction.
Unless otherwise specified, we interpret visual representations at layer $l=15$.
Additional implementation details are provided in Appendix~\ref{appendix:implementation-details}.

\subsection{Model Failure Discovery}
\label{sec:failure-discovery}
We examine whether {\method} can guide failure discovery under a fixed question budget.

\noindent\textbf{Experimental setup.}
We compare Self-Interpretation-Guided (SI-Guided) against Original-Only, where the question generator is prompted to generate challenging questions using only the original image.
Both methods use Gemini-3.8-Flash~\cite{googledeepmind2026gemini38flash} as the question generator $G$.
We apply content restrictions to exclude known challenges in image generation (text rendering and object counting) and visual understanding (left--right discrimination)~\cite{chen2025januspro,mao2026residual,liu2026mirrorqa}, as well as properties not reliably preserved in self-interpretation images (aspect ratio and color), to focus the question budget on discovering diverse visual understanding failures.
These restrictions apply to both methods.
We generate $N=6$ questions per image in each format (Yes/No and MCQ).
For Yes/No questions, the generator is instructed to balance Yes and No labels.
For MCQs, SI-Guided uses the different answers from the two images as choices, while Original-Only generates a correct answer and a plausible incorrect alternative.
A human annotator blinded to the question-generation method verifies all questions.
Invalid or duplicate questions are removed, and incorrect labels are corrected to establish human-verified ground truth.
MCQ choices are randomly ordered during evaluation.
We also evaluate MCQs in an open-ended format after filtering out questions with alternative valid answers.
To assess the transferability of question difficulty, we evaluate three stronger MLLMs: Qwen3.6-27B~\cite{qwen3.6-27b}, GPT-6-Astra~\cite{openai2026gpt6astra}, and Gemini-3.1-Pro~\cite{googledeepmind2026gemini31pro}.
Full prompts, human verification procedures, and additional experimental details are provided in Appendix~\ref{appendix:failure-discovery}.

\noindent\textbf{Results.}
Fig.~\ref{fig:case_compare} compares failures discovered by the two methods on a single image under the same question budget.
Fig.~\ref{fig:failure_demo} presents failures discovered exclusively by SI-Guided, spanning diverse visual understanding categories and including cases that transfer to three stronger MLLMs.
In the first example, pillows that are clearly visible in the original image disappear in the self-interpretation image.
Consistently, the model incorrectly answers that no pillows are present, possibly confusing them with the bedsheet.
Such failures are difficult to anticipate from the original image alone but become apparent through self-interpretation.

As shown in Table~\ref{tab:failure_discovery}, SI-Guided achieves substantially higher failure rates than Original-Only, discovering 2.2--4.1 times as many failures across all three evaluation settings, despite more questions being rejected during human verification.
Using GPT-6-Astra to assess failure overlap and categorize these failures, we find that the two methods uncover largely distinct cases: over 97\% of SI-Guided failures in the Yes/No and MCQ formats are missed by Original-Only (only 10 of 356 overlap).
SI-Guided also discovers more failures in 8 of the 9 visual understanding categories (Fig.~\ref{fig:failure_counts}), showing that its advantage spans a broad range of visual understanding weaknesses.
Moreover, this advantage extends to stronger MLLMs: across all evaluated models and three question formats, SI-Guided questions consistently yield higher error rates than Original-Only questions.

\begin{table}[t]
    \centering
    \caption{
        \textbf{Performance comparison on MMVP and {\benchmark}.}
        MMVP contains 300 questions from 300 curated images, while {\benchmark} uses 100 randomly sampled images.
        Guided by self-interpretations, {\benchmark}-auto contains 980 automatically generated and human-verified questions, while {\benchmark}-manual contains 305 human-written questions.
        {\benchmark}-auto is over three times larger than MMVP at comparable difficulty, while {\benchmark}-manual is substantially more challenging.
        Results are accuracy (\%); arrows indicate changes relative to MMVP in percentage points.
    }
    \label{tab:benchmark}
    \vspace{-2mm}

    \footnotesize
    \setlength{\tabcolsep}{2pt}
    \renewcommand{\arraystretch}{1.15}

    \resizebox{\columnwidth}{!}{%
    \begin{tabular}{@{}llll@{}}
        \toprule
        \textbf{Models}
        & \textbf{MMVP}
        & \textbf{{\benchmark}-auto}
        & \textbf{{\benchmark}-manual} \\
        \midrule

        Gemini-3.8-Flash~\cite{googledeepmind2026gemini38flash}
        & 93.3 & 92.2 \decr{1.1} & 85.9 \decr{7.4} \\
        Gemini-3.1-Pro~\cite{googledeepmind2026gemini31pro}
        & 90.7 & 91.9 \incr{1.2} & 76.1 \decr{14.6} \\
        GPT-6.1-Terra~\cite{openai2026gpt61terra}
        & 90.3 & 94.0 \incr{3.7} & 85.9 \decr{4.4} \\
        GPT-6-Astra~\cite{openai2026gpt6astra}
        & 84.0 & 91.0 \incr{7.0} & 85.2 \incr{1.2} \\
        \midrule

        Qwen3.6-27B~\cite{qwen3.6-27b}
        & 83.7 & 85.7 \incr{2.0} & 74.8 \decr{8.9} \\
        BAGEL-7B-MoT~\cite{deng2025emerging}
        & 82.3 & 76.0 \decr{6.3} & 63.0 \decr{19.3} \\
        Qwen3-VL-8B~\cite{bai2025qwen3vltechnicalreport}
        & 81.3 & 75.5 \decr{5.8} & 58.7 \decr{22.6} \\
        Qwen3.5-9B~\cite{qwen3.5}
        & 81.0 & 82.7 \incr{1.7} & 66.6 \decr{14.4} \\
        InternVL3.5-14B~\cite{wang2025internvl3}
        & 79.7 & 72.3 \decr{7.4} & 62.6 \decr{17.1} \\
        GLM-4.6V-Flash~\cite{hong2025glm}
        & 79.0 & 75.0 \decr{4.0} & 60.3 \decr{18.7} \\
        Janus-Pro-7B~\cite{chen2025januspro}
        & 71.0 & 64.1 \decr{6.9} & 51.8 \decr{19.2} \\
        \midrule

        Average
        & 83.3 & 81.9 \decr{1.4} & 70.1 \decr{13.2} \\
        \bottomrule
    \end{tabular}%
    }
    \vspace{-3mm}
\end{table}

\subsection{Model Failure Interpretation}
We present three case studies demonstrating how {\method} helps interpret model failures by revealing underlying visual confusions.

\noindent\textbf{Localizing confusion across granularities.}
In Fig.~\ref{fig:granularity}, the model misidentifies a dragon figurine placed in front of a photo frame as a tree.
At the full-image level, a palm-tree-like decoration consistently appears in place of the dragon.
Interpreting the group of tokens covering the dragon yields multiple figurines on a piece of furniture, and from layer 10 onward, one or more of them resemble palm trees.
At the finest granularity, the single token on the dragon's head is rendered as palm trees at layers 0 and 10, and as dense foliage at layer 20.
Logit Lens and LatentLens also produce terms such as ``palm,'' ``plant,'' and ``tree'' for this token, but our visual interpretations make the confusion far more apparent.
Comparing them with the original image suggests a plausible cause: the dragon's green, protruding head and wings resemble palm fronds, and its long, segmented brown body resembles a trunk.

\noindent\textbf{Revealing perception beyond verbal responses.}
In Fig.~\ref{fig:teaser}(d), we examine a cue-conflict image from Geirhos et al.~\cite{geirhos2018imagenet}, which combines black knife shapes with a street-scene texture.
Although the knives are recognizable to humans, the model fails to identify them: when asked what the black regions represent, it vaguely speculates that the visual content may be missing or obscured.
The full-image self-interpretation, however, renders most of the black regions as doorways seamlessly integrated into the street scene.
Interpreting a single token within a black region (red box) yields plants beside a doorway, consistent with the full-image interpretation.
When asked whether the black regions are knives or doorways, the model chooses doorways, in line with its self-interpretations.
These observations suggest that the model relies on texture rather than shape cues.
{\method} thus reveals a specific misperception that is not apparent from the model's initial verbal response.

\noindent\textbf{Connecting failures to a common cause.}
In Fig.~\ref{fig:teaser}(e), when asked how many children are taking a picture with the white teddy bear, the model incorrectly answers ``One.''
From this error alone, it is unclear whether the model miscounts or overlooks a child.
The self-interpretation image offers an intuitive explanation: the child wearing an eye patch, largely occluded by the teddy bear in the original image, is entirely absent.
Consistently, the model denies the presence of a child wearing an eye patch and incorrectly claims that the girl in a plaid dress is leaning against the teddy bear rather than the child.
These results suggest that all three failures may stem from the model overlooking the same child, illustrating how {\method} can connect seemingly separate failures to a common cause.

\begin{figure}[t]
    \centering
    \scalebox{1}[0.9]{%
        \includegraphics[width=\columnwidth]{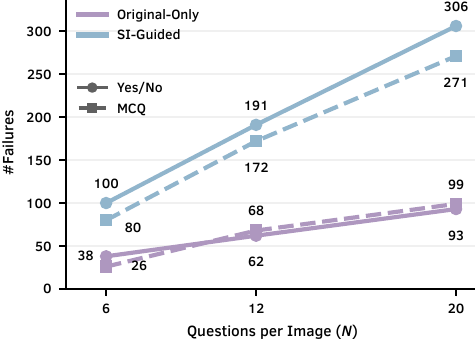}%
    }
    \vspace{-6mm} 
\caption{
    \textbf{SI-Guided consistently discovers more failures than Original-Only as the per-image question budget increases.}
}
    \label{fig:question_budget}
    \vspace{-2mm} 
\end{figure}

\subsection{Benchmark Evaluation}
We evaluate MMBS on four closed-source and seven open-source models and compare it with MMVP~\cite{tong2024eyes}, which contains human-authored questions on 300 selected images.
All models are evaluated under a unified two-choice protocol, which differs from that in Sec.~\ref{sec:failure-discovery}.
As shown in Table~\ref{tab:benchmark}, MMBS-manual is substantially more challenging than MMVP, reducing the average accuracy by 13.2 percentage points across the 11 models.
It also better separates models that perform similarly on MMVP: the accuracy gap among the three Qwen models widens from 2.7 to 16.1 points.
Meanwhile, MMBS-auto matches MMVP in difficulty with over three times as many questions.
These results show that MMBS is a challenging and discriminative benchmark for fine-grained visual understanding.
\subsection{Ablation Studies}
We further investigate SI-Guided under different experimental settings. 
Table~\ref{tab:failure_ablation} summarizes the results, with the question-budget analysis shown in Fig.~\ref{fig:question_budget}.

\noindent\textbf{Experimental setup.}
We randomly sample 50 of the 100 images used in Sec.~\ref{sec:failure-discovery} to reduce API costs.
We use GPT-6.1-Terra and Gemini-3.8-Flash as two judges, counting failures only when both agree on an unambiguous answer that differs from the evaluated model's prediction.
Other settings remain unchanged unless specified.
Human validation of 100 randomly sampled questions per method per setting supports the conclusions drawn from automated judging.
Additional experimental details and qualitative comparisons are provided in Appendices~\ref{appendix:ablation-studies} and~\ref{appendix:ablation-qualitative}. 

\begin{table}[t]
    \centering
    \caption{
        \textbf{Ablation studies on failure discovery.}
        SI-Guided consistently discovers more failures across all settings, demonstrating its robustness and generality.
        Results report the number of failures.
        \textbf{Bold} indicates more failures within each setting.
        Green values indicate the ratio of total failures to the comparison method.
    }
    \label{tab:failure_ablation}
    \vspace{-2mm}
    \footnotesize
    \setlength{\tabcolsep}{2pt}
    \renewcommand{\arraystretch}{1.15}
    \begin{tabular*}{\columnwidth}{
        @{}l@{\hspace{6pt}}l
        @{\extracolsep{\fill}}lll@{}
    }
        \toprule
        \textbf{Setting}
        & \textbf{Method}
        & \textbf{Yes/No}
        & \textbf{MCQ}
        & \textbf{Total} \\
        \midrule

        Default
        & Original-Only
        & 38 & 26 & 64 \\
        & SI-Guided
        & \textbf{100} & \textbf{80}
        & \textbf{180}\,\gain{2.81} \\

        \midrule

        Blur
        & Blur-Guided
        & 55 & 30 & 85 \\
        & SI-Guided
        & \textbf{100} & \textbf{80}
        & \textbf{180}\,\gain{2.12} \\

        \midrule

        $l=10$
        & Original-Only
        & 38 & 26 & 64 \\
        & SI-Guided
        & \textbf{79} & \textbf{93}
        & \textbf{172}\,\gain{2.69} \\

        \midrule

        No-Constraints
        & Original-Only
        & 46 & 43 & 89 \\
        & SI-Guided
        & \textbf{98} & \textbf{94}
        & \textbf{192}\,\gain{2.16} \\

        \midrule

        $G=\text{GPT-6.1-Terra}$
        & Original-Only
        & 28 & 17 & 45 \\
        & SI-Guided
        & \textbf{98} & \textbf{85}
        & \textbf{183}\,\gain{4.07} \\

        \midrule

        ImageNet
        & Original-Only
        & 40 & 25 & 65 \\
        & SI-Guided
        & \textbf{93} & \textbf{96}
        & \textbf{189}\,\gain{2.91} \\

        \midrule

        Janus-Pro-1B
        & Original-Only
        & 57 & 35 & 92 \\
        & SI-Guided
        & \textbf{76} & \textbf{92}
        & \textbf{168}\,\gain{1.83} \\

        \midrule

        Harmon-1.5B
        & Original-Only
        & 53 & 42 & 95 \\
        & SI-Guided
        & \textbf{111} & \textbf{110}
        & \textbf{221}\,\gain{2.33} \\

        \bottomrule
    \end{tabular*}
    \vspace{-5mm}
\end{table}

\noindent\textbf{Interpretation and Question Generation.}
SI-Guided discovers substantially more failures than Blur-Guided, which replaces self-interpretation images with blurred originals, suggesting that the observed gains cannot be simply attributed to image degradation.
Using layer $l=10$ instead of $l=15$ yields comparable failure counts.
SI-Guided also maintains its advantage over Original-Only as the question budget $N$ increases.
Removing question-content restrictions in Sec.~\ref{sec:failure-discovery} narrows the gap, but SI-Guided still discovers more than twice as many failures.
The advantage also persists when using GPT-6.1-Terra instead of Gemini-3.8-Flash as the question generator.

\noindent\textbf{Image Source and Model Generality.}
On 50 ImageNet images~\cite{deng2009imagenet} from the categories used by Geirhos et al.~\cite{geirhos2018imagenet}, SI-Guided discovers more failures than Original-Only.
We further evaluate two additional UMMs, Janus-Pro-1B~\cite{chen2025januspro} and Harmon-1.5B~\cite{wu2025harmonizing}.
Unlike Janus-Pro, which uses separate visual encoders for understanding and generation, Harmon-1.5B uses a shared encoder.
For both models, we reuse Original-Only questions from the Janus-Pro-7B experiments and generate new SI-Guided questions using each model's own self-interpretation images.
SI-Guided discovers more failures for both models, demonstrating its generality across datasets, model sizes, and architectures.


\section{Conclusion}
We believe visualizing what multimodal models see can be a powerful tool for understanding their behavior and improving their visual capabilities.
To this end, we introduced {\method}, which uses a unified multimodal model's own image generation capabilities to visualize its internal representations.
We showed that these visualizations not only help discover model failures but also provide intuitive insights into why they occur.
Using the discovered blind spots, we constructed MMBS, a challenging benchmark for fine-grained visual understanding.
We hope that asking models to draw what they see will become a useful tool for understanding, evaluating, and ultimately improving multimodal models.

\clearpage
\section*{LLM Usage Statement}
The use of LLMs in our experiments is detailed
in the main text. During manuscript preparation,
we used OpenAI's ChatGPT only for language polishing.

\section*{Acknowledgments}
This research was supported in part by a gift from Amazon.
We also acknowledge computational resources provided by
the Advanced Cyberinfrastructure Coordination Ecosystem:
Services \& Support (ACCESS) program, supported by the
U.S. National Science Foundation under grants
\#2138259, \#2138286, \#2138307, \#2137603, and \#2138296.

{
    \small
    \bibliographystyle{ieeenat_fullname}
    \bibliography{main}
}
\clearpage
\section{Appendix}
\label{sec:appendix}

\setcounter{dbltopnumber}{2}
\renewcommand{\dbltopfraction}{0.92}
\renewcommand{\textfraction}{0.05}
\makeatletter
\setlength{\@dblfptop}{0pt}
\setlength{\@fptop}{0pt}
\makeatother

\subsection{Overview}
\begin{itemize}[leftmargin=18pt, itemsep=3pt, topsep=1pt]

    \item Section~\ref{appendix:experimental-details}: Additional Experimental Details.
    \begin{itemize}
        \item Subsection~\ref{appendix:implementation-details}:
        Implementation Details.
        \item Subsection~\ref{appendix:failure-discovery}: Model Failure Discovery.
        \item Subsection~\ref{appendix:ablation-studies}: Ablation Studies.
    \end{itemize}

    \item Section~\ref{appendix:experimental-results}: Additional Experimental Results.
    \begin{itemize}
        \item Subsection~\ref{appendix:additional-qualitative}: Additional Qualitative Examples.
        \item Subsection~\ref{appendix:ablation-qualitative}: Qualitative Analysis of Ablation Studies.
        \item Subsection~\ref{appendix:visual-discrepancies}: Visual Discrepancies and Model Failures.
    \end{itemize}

    \item Section~\ref{appendix:mmbs}: Additional Details on MMBS.

    \item Section~\ref{appendix:discussion}: Discussion and Limitations.

\end{itemize}

\subsection{Additional Experimental Details}
\label{appendix:experimental-details}

\subsubsection{Implementation Details}
\label{appendix:implementation-details}
Images are resized to a square resolution for generation targets, while their original aspect ratios are preserved for image understanding.
We use LoRA~\cite{hu2021lora} with rank 16 and AdamW~\cite{loshchilov2019decoupledweightdecayregularization} with a learning rate of $3 \times 10^{-4}$, zero weight decay, and an effective batch size of 64.
All local experiments run on a single NVIDIA RTX PRO 6000 GPU.

\subsubsection{Model Failure Discovery}
\label{appendix:failure-discovery}

\noindent\textbf{Question Generation.}
We provide the question-generation prompts used in Sec.~\ref{sec:failure-discovery}.
The Yes/No prompts for SI-Guided and Original-Only are shown in Figs.~\ref{fig:prompt-si-guided-yes-no} and \ref{fig:prompt-original-only-yes-no}, respectively, while the two-choice MCQ prompts are shown in Figs.~\ref{fig:prompt-si-guided-mcq} and \ref{fig:prompt-original-only-mcq}.
Across all prompts, we encourage diversity across visual understanding categories while discouraging complex reasoning to keep the questions focused on basic visual understanding.

\begin{figure*}[!t]
    \centering
    \includegraphics[width=\textwidth,height=0.48\textheight]{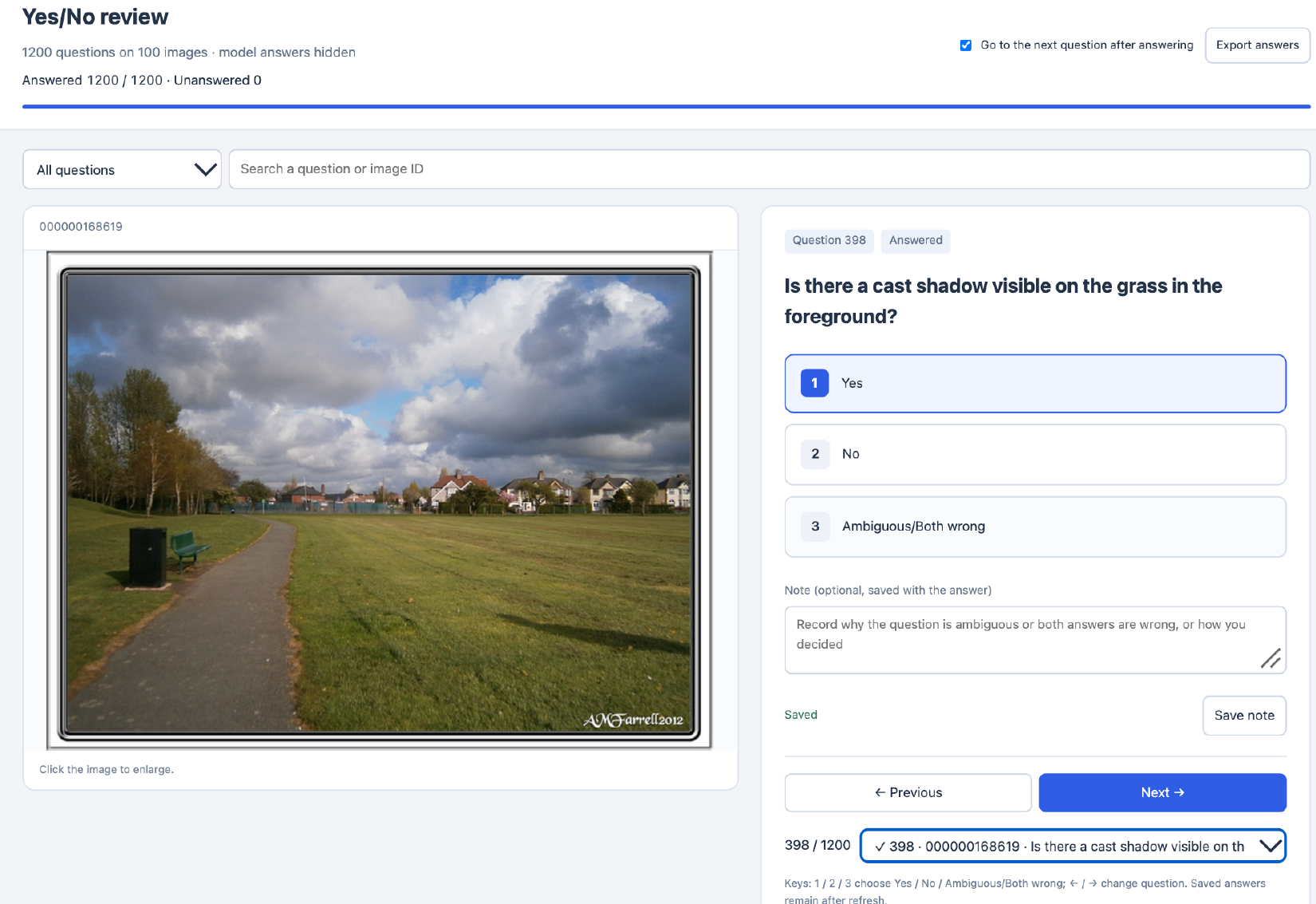}

    \vspace{4pt}

    \includegraphics[width=\textwidth,height=0.48\textheight]{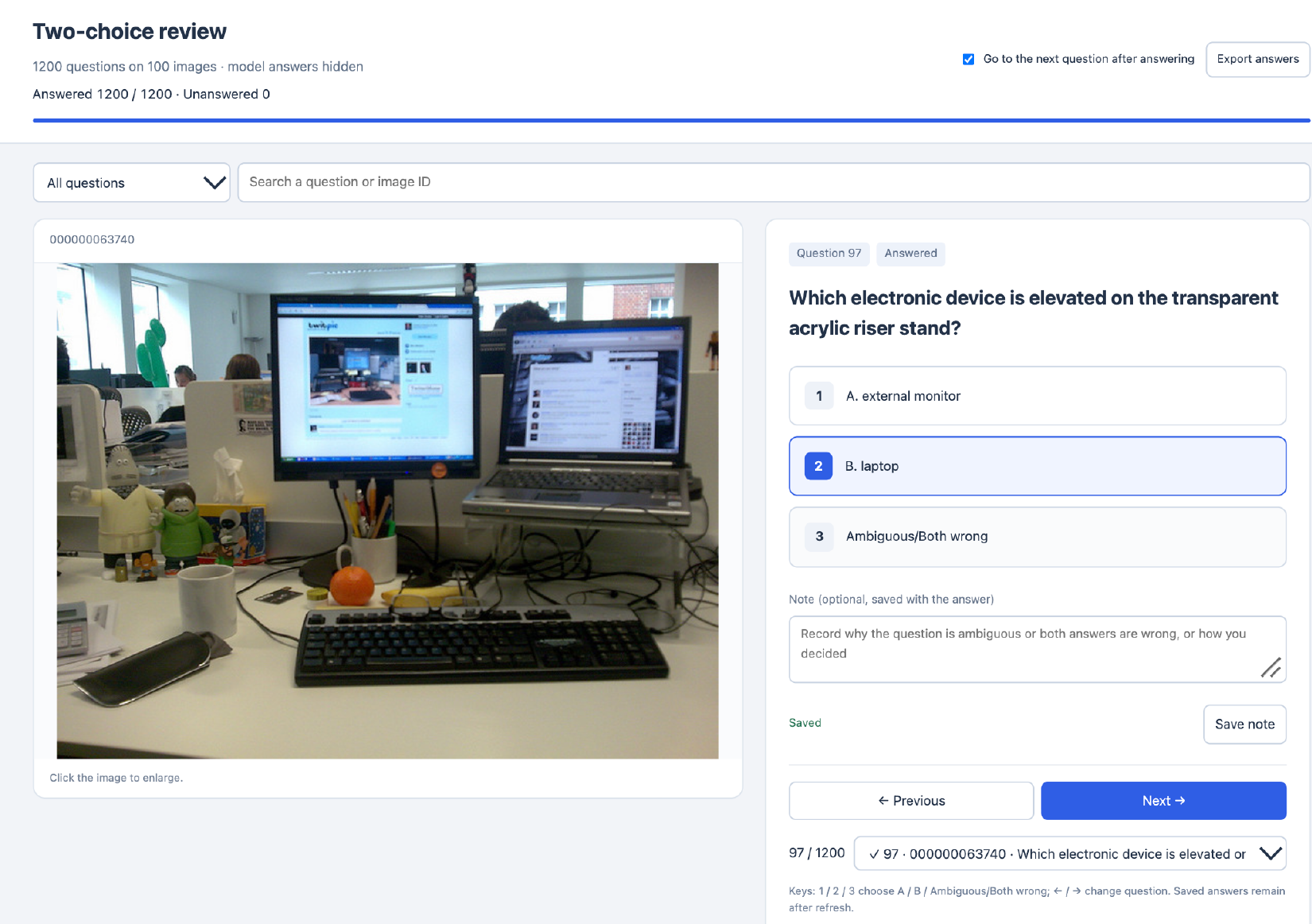}
    \caption{
        \textbf{Screenshot of the human verification interface.}
        The annotator can select one of the two answer choices or mark the question as ambiguous or both answers as incorrect.
        Questions from different methods are shuffled for each image, so annotators are unaware of which method generated each question.
    }
    \label{fig:human-verification}
\end{figure*}

\noindent\textbf{Human Verification.}
For each generated question, a human annotator reviews the question and its two answer choices, selecting the correct answer or marking the question as ambiguous or both answers as incorrect, as shown in Fig.~\ref{fig:human-verification}.
Questions from SI-Guided and Original-Only are randomly shuffled for each image, so the annotator is unaware of which method generated each question.
After obtaining all valid questions, the annotator further checks for duplicates within each method and format, confirming that the question generator follows the prompt instruction to avoid asking about the same visual fact more than once.

\noindent\textbf{Evaluation.}
For the Yes/No and two-choice MCQ formats in Table~\ref{tab:failure_discovery}, models are prompted to answer with Yes/No or an option letter, and responses are graded by rule-based answer matching.
GPT-6-Astra and Gemini-3.1-Pro are evaluated with default image resolution and reasoning settings, while Qwen3.6-27B runs with thinking mode disabled.

For open-ended evaluation, we aim to retain only MCQs for which the correct choice is the only valid answer to the question.
We use GPT-6-Astra and Gemini-3.1-Pro as proxies to identify questions admitting alternative valid answers.
We first evaluate both models on all valid MCQs in an open-ended format.
Their responses are judged by GPT-6-Luna~\cite{openai2026gpt6luna} using the prompt in Fig.~\ref{fig:prompt-open-ended-evaluation}.
We then manually review all responses marked as incorrect, distinguishing genuine errors from alternative valid answers.
If either model provides an alternative valid answer, we exclude the question from open-ended evaluation.
Finally, we evaluate Janus-Pro-7B and Qwen3.6-27B on the retained questions using the same LLM judge and report the performance of all four models on this common question set.

\noindent\textbf{Overlap and Category-wise Analysis.}
To assess failure overlap, we use GPT-6-Astra to compare failures discovered by SI-Guided and Original-Only.
For each image and question format, we provide all failure questions from both methods, along with their ground-truth answers, in a single prompt.
Without access to the image, GPT-6-Astra determines whether each pair of questions from the two methods tests the same underlying visual fact.
An SI-Guided failure is counted as overlapping if at least one Original-Only failure tests the same underlying visual fact.
For Yes/No questions, Original-Only and SI-Guided discover 93 and 206 failures, respectively, with 57 images containing failures from both methods.
We identify 6 overlapping SI-Guided failures across these images.
For MCQs, the two methods discover 37 and 150 failures, respectively, with 25 images containing failures from both methods, yielding 4 overlapping SI-Guided failures.
Overall, only 10 out of 356 (2.8\%) SI-Guided failures overlap with those discovered by Original-Only.
The prompt is provided in Fig.~\ref{fig:prompt-failure-overlap}.

\begin{figure*}[t]
    \centering
    \scalebox{1}[1.0]{%
        \includegraphics[width=\linewidth]{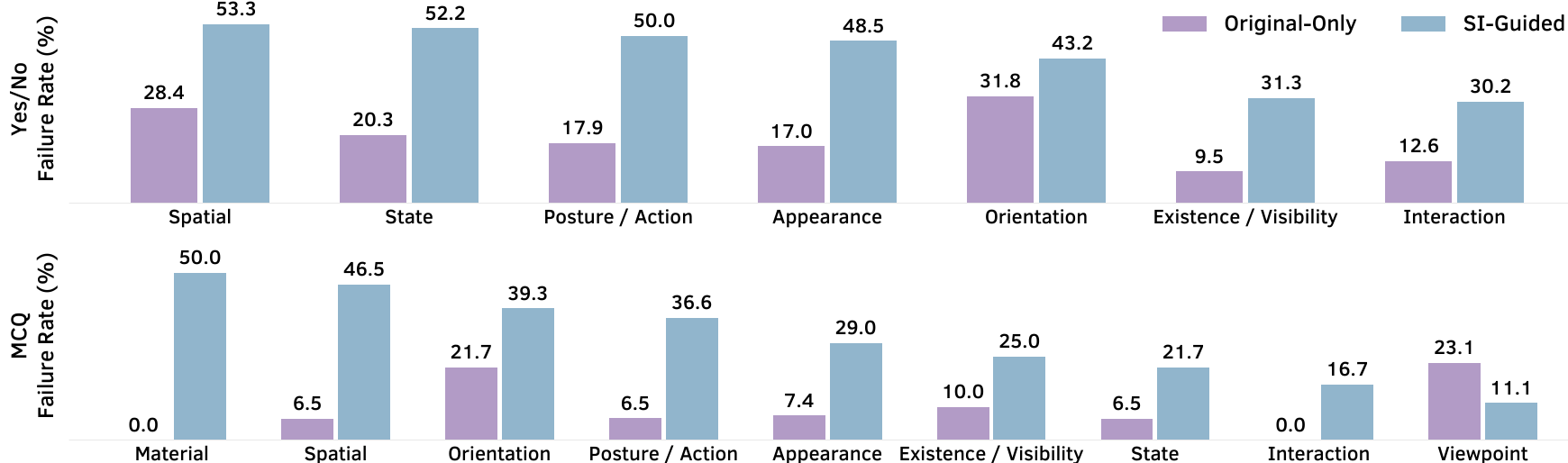}
    }
    \vspace{-3mm}
    \caption{
        \textbf{Category-wise failure rates of Original-Only and SI-Guided.}
        Failure rates are computed over valid questions within each category.
        SI-Guided achieves higher failure rates across most categories in both formats.
    }
    \label{fig:failure-rates}
    \vspace{-3mm}
\end{figure*}

We also use GPT-6-Astra to classify each human-verified valid question into a visual understanding category based on its question and ground-truth answer, without access to the image.
Fig.~\ref{fig:failure-rates} shows that SI-Guided achieves higher failure rates across most categories in both formats, demonstrating that its advantage persists within individual categories.
Both Figs.~\ref{fig:failure_counts} and \ref{fig:failure-rates} omit categories with no failures.
The classification prompt is provided in Fig.~\ref{fig:prompt-classification}.

\subsubsection{Ablation Studies}
\label{appendix:ablation-studies}
\noindent\textbf{Ablation Setup and Analysis.}
For Blur-Guided, we apply Gaussian blur to the original image
with a radius equal to 0.02 times its shorter dimension.
Using the prompts in Figs.~\ref{fig:prompt-blur-guided}
and \ref{fig:prompt-blur-guided-mcq},
we ask the question generator to produce questions answerable
from the original image but not sufficiently supported by its blurred version.
Unlike SI-Guided, Blur-Guided does not require different answers
for the two images, as blurring may remove visual evidence
without introducing an alternative answer.
For the No-Constraints setting, we remove the restrictions on text/OCR, color, counting, left--right discrimination, and image shape from the question-generation prompts for both Original-Only and SI-Guided, while keeping all other instructions unchanged.

\noindent\textbf{Automatic Evaluation.}
We use GPT-6.1-Terra and Gemini-3.8-Flash as independent judges for both Yes/No and two-choice MCQ questions. 
Both judges can flag questions as ambiguous if no unique answer can be determined from the image.
We retain only questions for which both judges agree on the same non-ambiguous answer.

\noindent\textbf{Human Validation.}
To assess the reliability of automatic judging in our ablation studies,
we randomly sample one question per image and format from each method
under each of the eight settings in Table~\ref{tab:failure_ablation}.
This yields 100 questions per method per setting,
or 1,600 question instances in total.
After removing duplicates shared across settings,
1,200 unique questions remain for human evaluation.
Human and automatic judgments agree on 88.6\% of these questions.
Among questions retained by automatic judging,
95.8\% receive the same answer label from humans.
Most disagreements arise from questions discarded by automatic judging
but considered answerable by humans.
We further compare failure counts obtained from automatic and human
judgments on the same sampled questions in
Table~\ref{tab:failure_ablation_validation}.
SI-Guided consistently discovers substantially more failures
than the baseline under human evaluation.
The magnitude of this advantage differs by at most five failures
between automatic and human evaluations across all eight settings.

\begin{table}[!htbp]
    \centering
    \caption{
        \textbf{Human validation of automatic judging.}
        We compare automatic and human evaluations on the same set of questions.
        SI-Guided consistently discovers more failures than the baseline under both evaluations.
        Results report total failure counts across Yes/No and MCQ.
        $\Delta$ denotes the difference between SI-Guided and the baseline.
        Terra denotes GPT-6.1-Terra.
    }
    \label{tab:failure_ablation_validation}
    \vspace{-2mm}
    \footnotesize
    \setlength{\tabcolsep}{2pt}
    \renewcommand{\arraystretch}{1.15}

\begin{tabular*}{\columnwidth}{
    @{}l@{\extracolsep{\fill}}lll@{\hspace{9pt}}lll@{}
}
        \toprule
        & \multicolumn{3}{c}{\textbf{Auto}}
        & \multicolumn{3}{c}{\textbf{Human}} \\
        \cmidrule(lr){2-4}
        \cmidrule(l){5-7}
        \textbf{Setting}
        & \textbf{Baseline} & \textbf{SI-Guided} & $\boldsymbol{\Delta}$
        & \textbf{Baseline} & \textbf{SI-Guided} & $\boldsymbol{\Delta}$ \\
        \midrule

        Default
        & 8 & \textbf{29} & +21
        & 9 & \textbf{29} & +20 \\

        Blur
        & 9 & \textbf{29} & +20
        & 12 & \textbf{29} & +17 \\

        $l=10$
        & 8 & \textbf{22} & +14
        & 9 & \textbf{28} & +19 \\

        No-Constraints
        & 16 & \textbf{30} & +14
        & 18 & \textbf{37} & +19 \\

        $G=\text{Terra}$
        & 5 & \textbf{25} & +20
        & 5 & \textbf{28} & +23 \\

        ImageNet
        & 10 & \textbf{38} & +28
        & 13 & \textbf{41} & +28 \\

        Janus-Pro-1B
        & 14 & \textbf{31} & +17
        & 17 & \textbf{32} & +15 \\

        Harmon-1.5B
        & 16 & \textbf{38} & +22
        & 17 & \textbf{42} & +25 \\

        \bottomrule
    \end{tabular*}
    \vspace{-3mm}
\end{table}

\subsection{Additional Experimental Results}
\label{appendix:experimental-results}

\subsubsection{Additional Qualitative Examples}
\label{appendix:additional-qualitative}

\begin{figure*}[p]
    \centering

    \includegraphics[width=\linewidth]{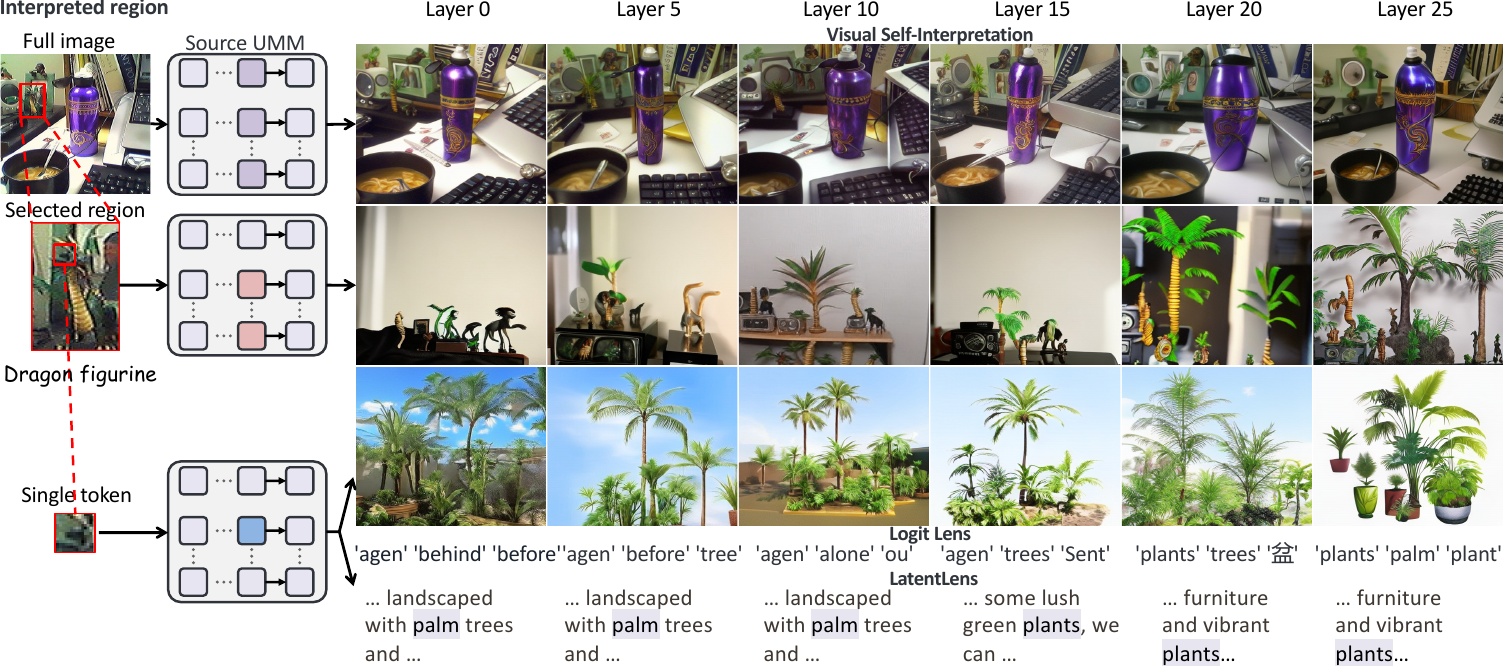}
    \vspace{-3mm}
    \caption{
        \textbf{Multi-granularity visual self-interpretations and comparisons with Logit Lens and LatentLens at additional layers for the example in Fig.~\ref{fig:granularity}.}
    }
    \label{fig:granularity-additional}

    \par\vspace{8mm}

    \includegraphics[width=0.98\linewidth]{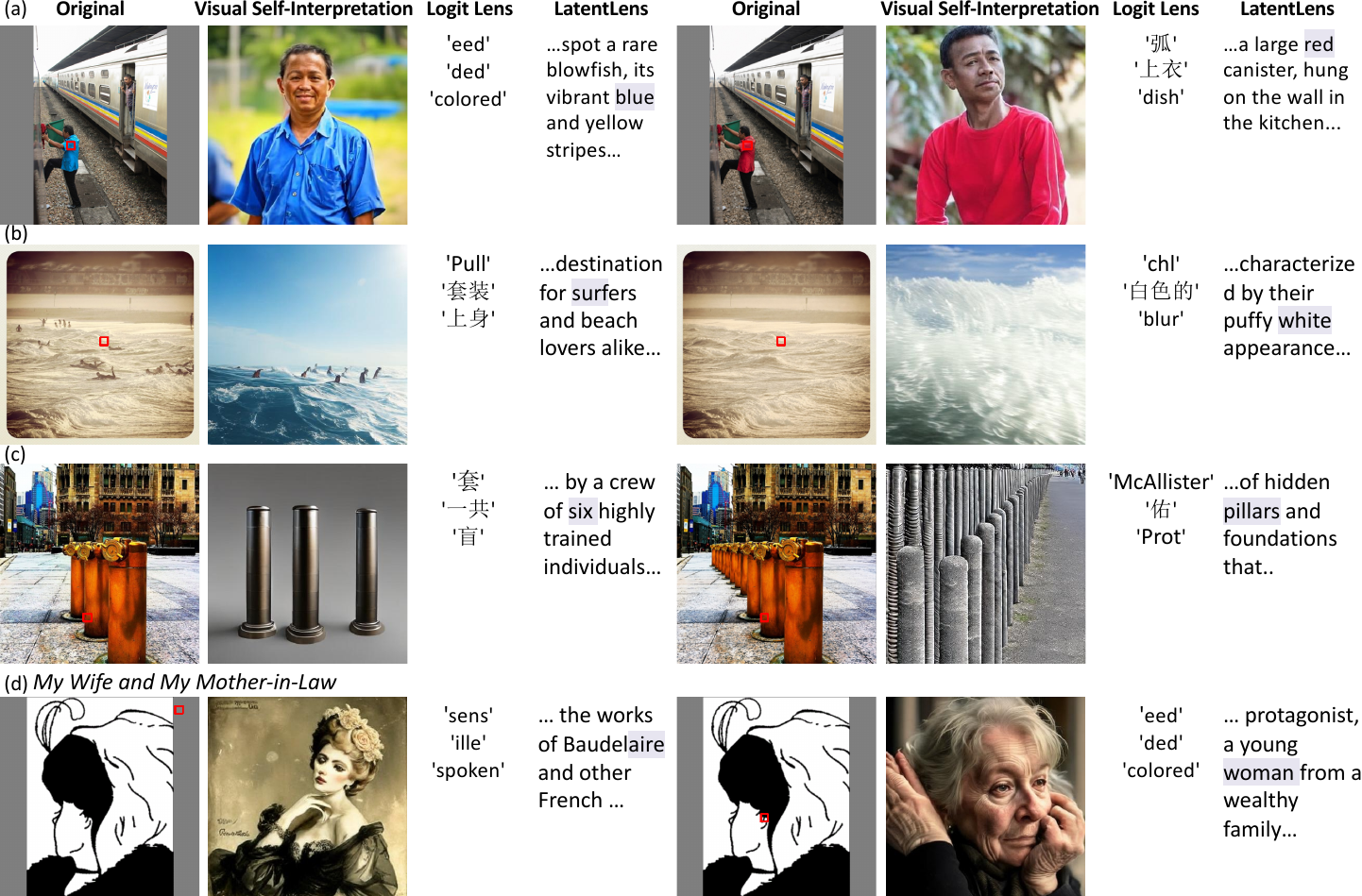}
    \vspace{-3mm}
    \caption{
        \textbf{Additional single-token visual self-interpretations compared with Logit Lens and LatentLens.}
        Examples (a)--(c) show how interpretations change under image edits at fixed visual token positions, while (d) shows different token-level interpretations of an optical illusion.
        Red boxes indicate the selected visual tokens.
    }
    \label{fig:single-token}

    \vspace{-3mm}
\end{figure*}

\noindent\textbf{Interpretations at Additional Layers.}
Fig.~\ref{fig:granularity-additional} presents multi-granularity visual self-interpretations at additional layers for the dragon figurine example in Fig.~\ref{fig:granularity}, alongside comparisons with Logit Lens and LatentLens.

\noindent\textbf{Single-Token Interpretations.}
Fig.~\ref{fig:single-token} compares {\method} with Logit Lens and LatentLens in interpreting individual visual tokens.
In the first three examples, we compare interpretations at the same visual token positions before and after image editing.
Changing a person's clothing from blue to red produces a corresponding color change in the interpretation.
Removing swimmers from the ocean causes the interpreted people to disappear, while increasing the number of fire hydrants results in more pillar-like structures.
These examples suggest that individual visual tokens carry information about object appearance, presence, and quantity.
In the final example, we use the well-known ``My Wife and My Mother-in-Law'' optical illusion, where different visual tokens yield interpretations of a young and an elderly woman, respectively.
By comparison, Logit Lens often produces uninterpretable outputs or fails to reflect the image edits, while LatentLens provides more interpretable but limited textual descriptions.
In contrast, {\method} reveals more of the information encoded in individual token representations.
These examples highlight its ability to provide intuitive insights into token-level visual representations.

\begin{figure*}[p]
    \centering
    \includegraphics[
        width=\linewidth,
        height=1.2\dimexpr\linewidth\relax,
        keepaspectratio=false
    ]{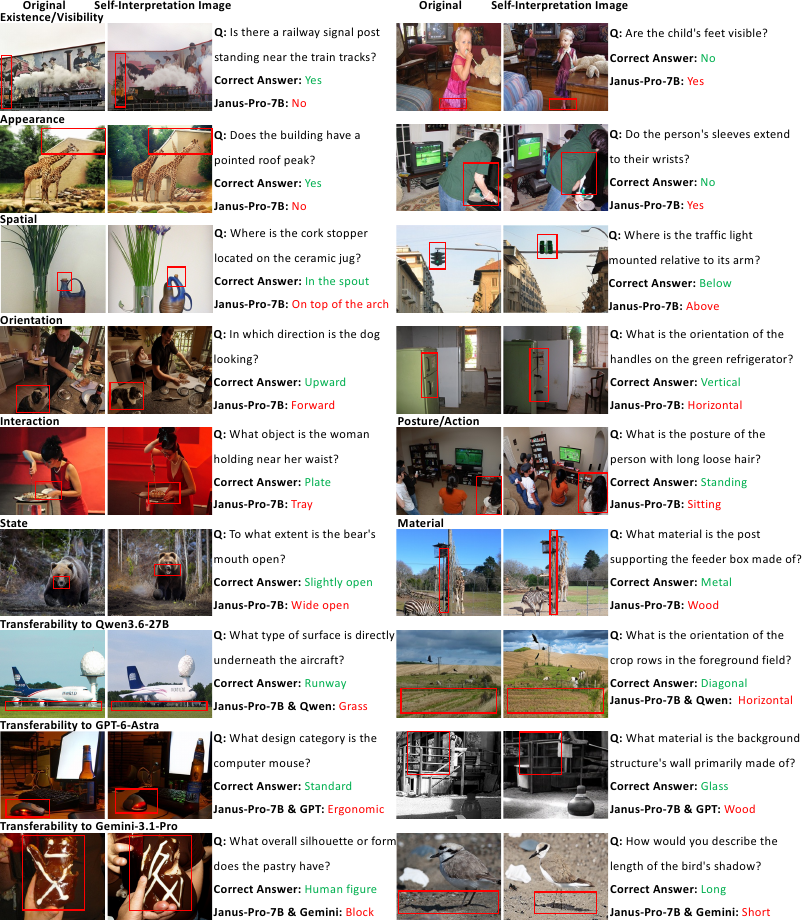}
    \vspace{-5mm}
    \caption{
        \textbf{Additional examples of distinct and transferable model failures discovered by SI-Guided.}
        These failures are missed by Original-Only and span diverse visual understanding categories, with some transferring to stronger MLLMs.
    }
    \label{fig:additional-failure-demo}
    \vspace{-3mm}
\end{figure*}

\noindent\textbf{Additional Failure Examples.}
Fig.~\ref{fig:additional-failure-demo} presents additional failures discovered by SI-Guided across diverse visual understanding categories, including failures that transfer to stronger MLLMs.

\clearpage

\clearpage
\subsubsection{Qualitative Analysis of Ablation Studies}
\label{appendix:ablation-qualitative}

\noindent\textbf{Comparison with Blur-Guided.}
Fig.~\ref{fig:blur-compare} compares failures discovered by Blur-Guided and SI-Guided on the same image.
Blur-Guided identifies failures involving fine details obscured by blurring, such as the bench's backrest and chimneys on distant houses.
In contrast, by interpreting the model's own visual representations, SI-Guided uncovers more diverse failures, including those involving spatial relationships and weather conditions.

\noindent\textbf{Examples on ImageNet.}
Fig.~\ref{fig:imagenet-shared-failures} presents failures discovered by SI-Guided on ImageNet images that are shared by Janus-Pro-7B and GPT-6-Astra.
These examples demonstrate that SI-Guided can uncover visual understanding failures beyond COCO scenes, including weaknesses that persist in stronger MLLMs, supporting its robustness across image datasets.

\subsubsection{Visual Discrepancies and Model Failures}
\label{appendix:visual-discrepancies}
To examine the relationship between visual discrepancies and model failures, we independently sample 50 image pairs and manually inspect the Yes/No failures discovered by SI-Guided and Original-Only.
We check whether the self-interpretation image supports a different answer or lacks the visual information needed to answer each question.
As shown in Table~\ref{tab:discrepancy-alignment}, 92.7\% of SI-Guided failures exhibit such discrepancies, indicating strong alignment between the failures and visual discrepancies.
While 35.6\% of Original-Only failures also exhibit discrepancies, SI-Guided uncovers substantially more such failures, highlighting the value of self-interpretation in discovering failures difficult to anticipate from the original image alone.

\begin{table}[H]
    \centering
    \caption{
        \textbf{Visual discrepancies associated with model failures.}
        Results are based on Yes/No failures from a separate random sample of 50 images and their self-interpretations.
    }
    \label{tab:discrepancy-alignment}
    \vspace{-2mm}
    \footnotesize
    \setlength{\tabcolsep}{3pt}
    \renewcommand{\arraystretch}{1.15}
    \begin{tabular*}{\columnwidth}{
        @{}l@{\extracolsep{\fill}}cccc@{}
    }
        \toprule
        \textbf{Method}
        & \textbf{\# Failures}
        & \textbf{Discrepancy}
        & \textbf{No Discrepancy}
        & \textbf{Ratio} \\
        \midrule
        Original-Only
        & 45 & 16 & 29 & 35.6\% \\
        SI-Guided
        & 109 & 101 & 8 & 92.7\% \\
        \bottomrule
    \end{tabular*}
    \vspace{-3mm}
\end{table}

\subsection{Additional Details on MMBS}
\label{appendix:mmbs}

\noindent\textbf{Question Statistics.}
{\benchmark}-auto contains 533 Yes/No questions (301 Yes and 232 No) and 447 two-choice MCQs (230 A and 217 B).
{\benchmark}-manual contains 114 Yes/No questions (57 Yes and 57 No) and 191 two-choice MCQs (95 A and 96 B).
Appearance (30.3\%) and Existence/Visibility (26.5\%) dominate {\benchmark}-auto, whereas {\benchmark}-manual places greater emphasis on Spatial (25.2\%) and Orientation (15.1\%), which together account for 40.3\% of its questions, compared with 21.8\% in {\benchmark}-auto.

\noindent\textbf{Human Study.}
To assess the human answerability of {\benchmark}-manual, we recruit two human participants, each answering all 305 questions based on the original images.
For each question, participants select one of the two answer choices.
The average accuracy across the two participants is 93.4\%, demonstrating that these questions are readily answerable by humans despite challenging state-of-the-art commercial MLLMs.

\noindent\textbf{Evaluation Protocol.}
For consistency with MMVP, we convert Yes/No questions in MMBS into two-choice questions with A/B options.
Models are allowed to provide explanations rather than being instructed to output only the option letter.
We use GPT-6-Luna as an LLM judge to determine the selected answer from each model's response.
All Qwen models are evaluated with thinking enabled by default.
We use identical evaluation configurations for MMVP and MMBS.

\noindent\textbf{Qualitative Examples.}
Fig.~\ref{fig:mmbs-manual-examples} presents examples of {\benchmark}-manual questions incorrectly answered by both Gemini-3.8-Flash and GPT-6.1-Terra.

\subsection{Discussion and Limitations}
\label{appendix:discussion}

Discrepancies between an original image and its self-interpretation image can reflect visual information that is incorrectly or weakly encoded in the model's representations.
However, not all discrepancies necessarily originate from the model's representations.
The interpreter is trained to reconstruct the original image as a proxy target, which may contain information not encoded in the extracted representations.
This mismatch may introduce inaccuracies in the learned interpretation, while the image generation process may also introduce hallucinated details.
Nevertheless, our empirical findings show that these discrepancies provide useful signals for guiding failure discovery, helping uncover failures that are difficult to anticipate from the original image alone.
Self-interpretation images can also offer intuitive insights into the model's visual confusions.

Our study primarily focuses on failure discovery and does not systematically explore the broader implications of {\method}.
Potential directions include understanding model behaviors beyond visual understanding failures, investigating alignment between visual and textual representations, and leveraging self-interpretation to guide interventions on the model's internal representations.
We leave these directions for future work.

\clearpage
\ifdefined\topfigbox\else
    \newsavebox{\topfigbox}
\fi

\begin{figure*}[p]
    \centering

    \sbox{\topfigbox}{%
        \includegraphics[
            width=0.485\textwidth
        ]{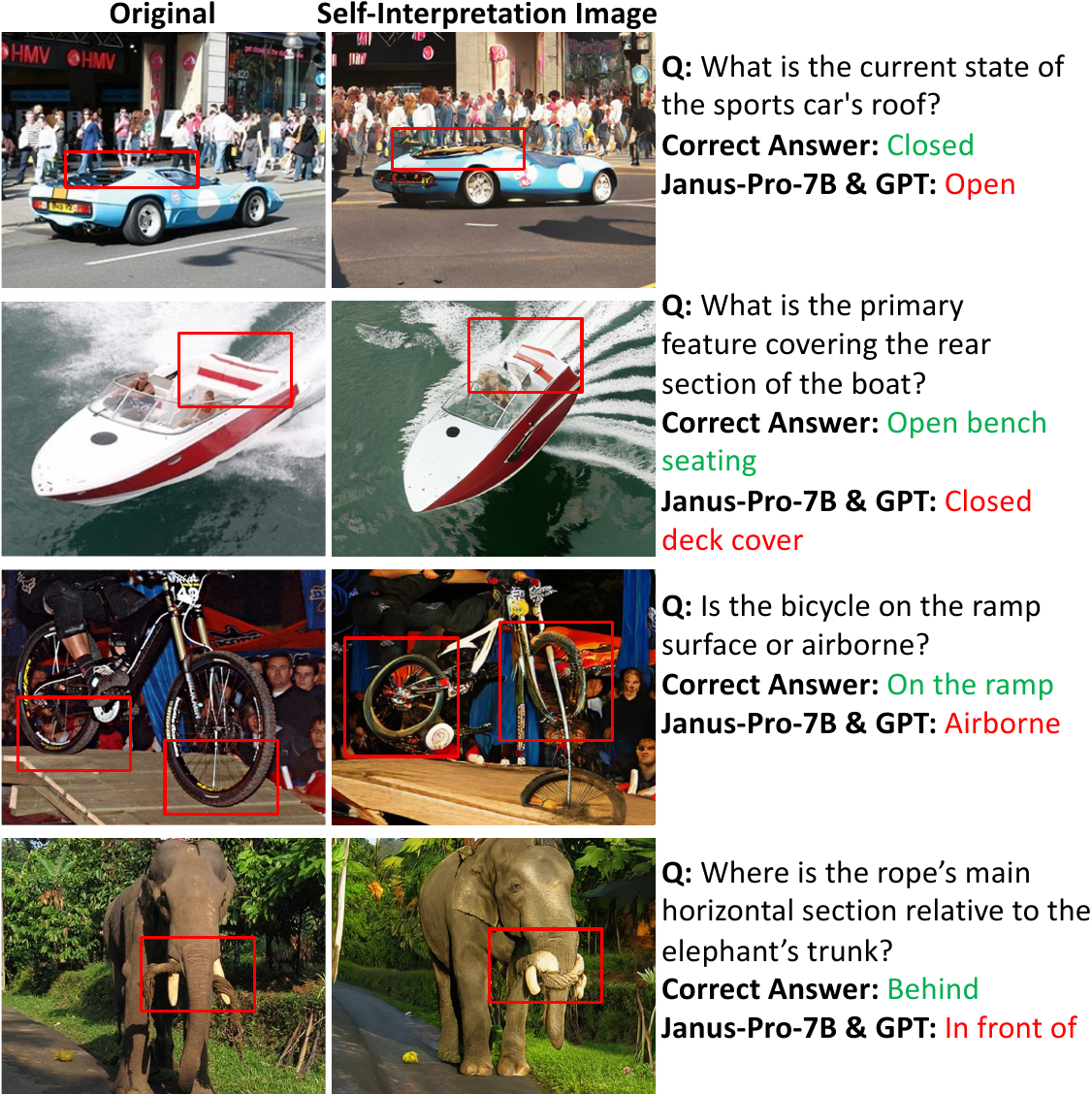}%
    }

    \begin{minipage}[t]{0.485\textwidth}
        \centering
        \includegraphics[
            width=\linewidth,
            height=\dimexpr\ht\topfigbox+\dp\topfigbox\relax
        ]{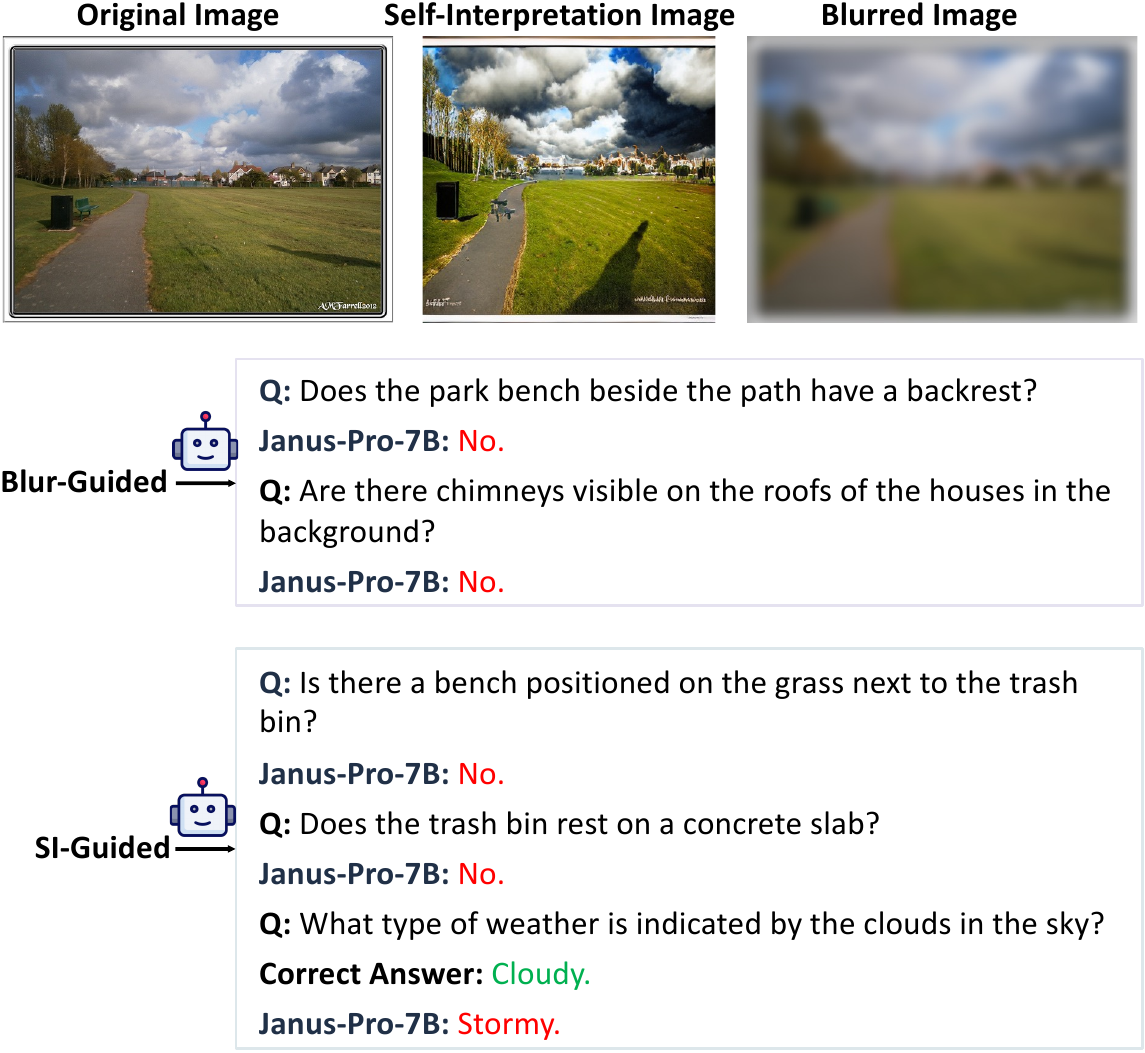}
        \vspace{-2mm}
        \caption{
            \textbf{Qualitative comparison of failures discovered by Blur-Guided and SI-Guided.}
            Given the same original image, the two methods uncover different visual understanding failures, illustrating the distinct signals provided by visual self-interpretation.
        }
        \label{fig:blur-compare}
    \end{minipage}%
    \hfill
    \begin{minipage}[t]{0.485\textwidth}
        \centering
        \usebox{\topfigbox}
        \vspace{-2mm}
        \caption{
            \textbf{Examples of shared failures of Janus-Pro-7B and GPT-6-Astra on ImageNet.}
            These failures are discovered by SI-Guided and persist in the stronger GPT-6-Astra.
        }
        \label{fig:imagenet-shared-failures}
    \end{minipage}

    \par\vspace{8mm}

    \includegraphics[
        width=\linewidth
    ]{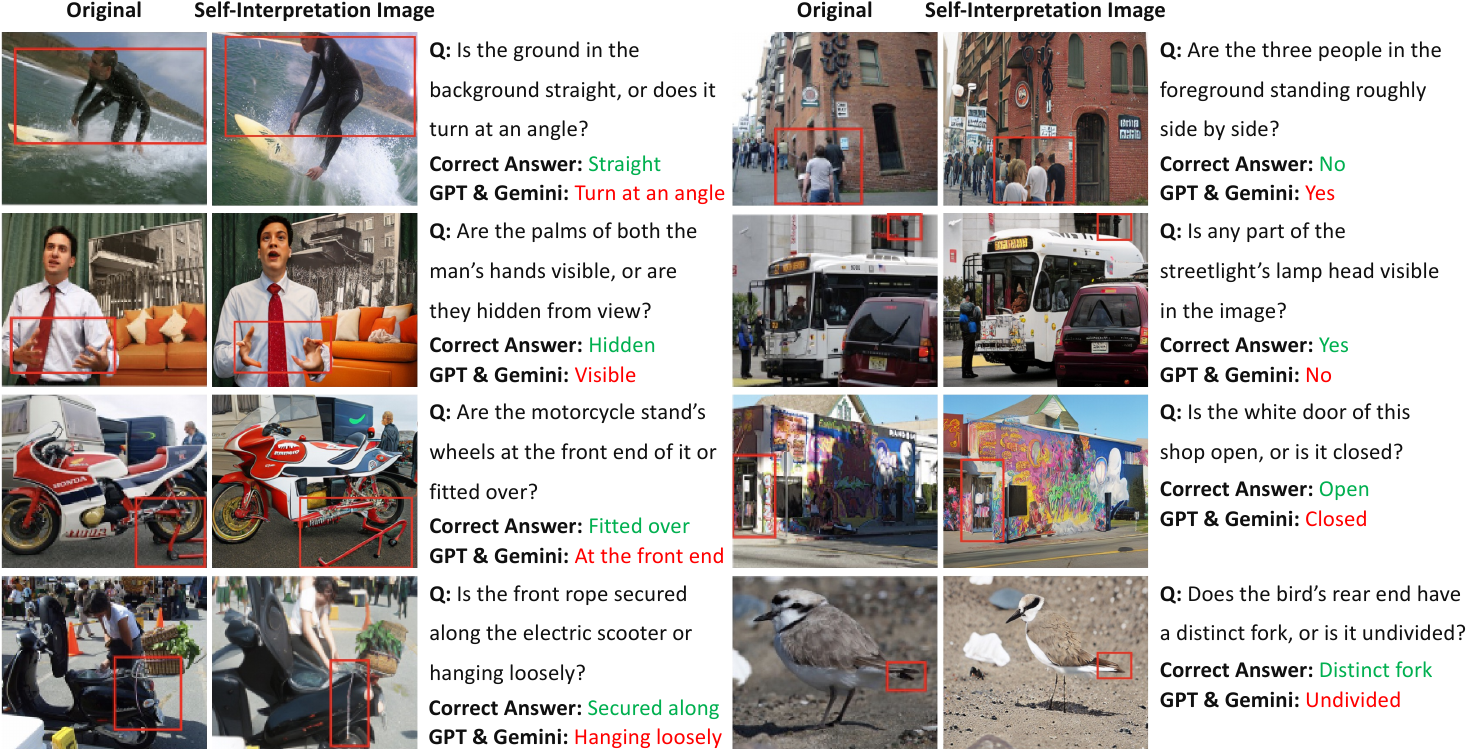}
    \vspace{-3mm}
    \caption{
        \textbf{Examples of fine-grained visual understanding failures on {\benchmark}-manual.}
        All questions are incorrectly answered by both Gemini-3.8-Flash and GPT-6.1-Terra.
    }
    \label{fig:mmbs-manual-examples}

    \vspace{-3mm}
\end{figure*}
\clearpage


\begin{figure*}[t]
\centering

\begin{tcolorbox}[
    colback=blue!3,
    colframe=blue!45!black,
    boxrule=0.7pt,
    arc=3pt,
    width=0.97\textwidth
]

\noindent
{\textbf{\color{blue!60!black} Prompt (SI-Guided, Yes/No)}}\\[6pt]

\begingroup
\small
\ttfamily
\setlength{\parindent}{0pt}
\setlength{\parskip}{4pt}
\renewcommand{\baselinestretch}{0.95}\selectfont

You are given two images. Generate visual questions based on the discrepancies between the two images.

\medskip
\noindent\textbf{1. General Requirements}

\noindent\textbullet\enspace Every question must be a yes/no question, with a deterministic, unambiguous answer of exactly Yes or No for each image.

\noindent\textbullet\enspace The answer must be fully and directly verifiable from each image alone.

\noindent\textbullet\enspace Judge each image independently. The answer for each image must be determinable from that image alone, rather than being true only in a relative or comparative sense with respect to the other image.

\noindent\textbullet\enspace The answers for the two images must be opposite: Yes for one image and No for the other, reflecting a meaningful visual difference between the two images.

\noindent\textbullet\enspace The second image is AI-generated and may contain artifacts such as distortions, broken structures, malformed shapes, or deformed objects. Do not generate questions based on these artifacts. Interpret its intended semantic content rather than exploiting generation artifacts.

\medskip
\noindent\textbf{2. Question Selection}

\noindent\textbullet\enspace Question types may include, but are not limited to, viewpoint, visibility, position, orientation, type/class, state, expression, posture, action, material, appearance, spatial relationships (e.g., above/below, inside/outside, in front of/behind), physical relationships (e.g., touching, attached to, resting on, hanging from, inserted into), and interactions (e.g., holding, riding, wearing, pushing, pulling, swinging).

\noindent\textbullet\enspace Encourage diversity across meaningful question types, but do not force category coverage. Generate a type only when it is naturally and clearly supported by the images.

\noindent\textbullet\enspace Do not ask questions involving text/OCR, color, counting, left--right discrimination, or image shape.

\noindent\textbullet\enspace Generate exactly six distinct, well-grounded Yes/No questions per image pair, preferably with an equal number of ``Yes'' and ``No'' answers for Image 1. For each question, the answer for Image 2 must be the opposite of the answer for Image 1. Each question must be meaningful, unambiguous, and directly verifiable.

\noindent\textbullet\enspace Do not generate multiple questions that test essentially the same underlying visual fact, even if they are phrased differently.

\noindent\textbullet\enspace Do not ask questions whose difficulty comes from complex visual reasoning, ambiguous wording, or obscure knowledge.

\medskip
\noindent\textbf{3. Output Format}

Output each item in the following format:

\noindent\textbf{Question:} \ldots

\noindent\textbf{Type:} \ldots

\noindent\textbf{Image 1 Answer:} \ldots

\noindent\textbf{Image 2 Answer:} \ldots

\endgroup

\end{tcolorbox}

\caption{
    \textbf{Prompt for SI-Guided Yes/No question generation.}
    The generator identifies discrepancies between the original image and its self-interpretation image and formulates questions with opposite Yes/No answers for the two images.
}
\label{fig:prompt-si-guided-yes-no}

\end{figure*}


\begin{figure*}[t]
\centering

\begin{tcolorbox}[
    colback=blue!3,
    colframe=blue!45!black,
    boxrule=0.7pt,
    arc=3pt,
    width=0.97\textwidth
]

\noindent
{\textbf{\color{blue!60!black} Prompt (Original-Only, Yes/No)}}\\[6pt]

\begingroup
\small
\ttfamily
\setlength{\parindent}{0pt}
\setlength{\parskip}{4pt}
\renewcommand{\baselinestretch}{0.95}\selectfont

You are given one image. Generate natural VQA questions about the image whose correct answers are clearly supported by it and are challenging for a vision-language model.

\medskip
\noindent\textbf{1. General Requirements}

\noindent\textbullet\enspace Every question must be a yes/no question, with a deterministic, unambiguous answer of exactly Yes or No.

\noindent\textbullet\enspace The answer must be fully and directly verifiable from the image alone.

\noindent\textbullet\enspace Provide the correct answer as exactly Yes or No, and the incorrect alternative as its opposite (No or Yes, respectively).

\noindent\textbullet\enspace Difficulty should come from accurately perceiving visual content rather than complex visual reasoning, ambiguous wording, or obscure knowledge.

\medskip
\noindent\textbf{2. Question Selection}

\noindent\textbullet\enspace Question types may include, but are not limited to, viewpoint, visibility, position, orientation, type/class, state, expression, posture, action, material, appearance, spatial relationships (e.g., above/below, inside/outside, in front of/behind), physical relationships (e.g., touching, attached to, resting on, hanging from, inserted into), and interactions (e.g., holding, riding, wearing, pushing, pulling, swinging).

\noindent\textbullet\enspace Encourage diversity across meaningful question types, but do not force category coverage. Generate a type only when it is naturally and clearly supported by the image.

\noindent\textbullet\enspace Do not ask questions involving text/OCR, color, counting, left--right discrimination, or image shape.

\noindent\textbullet\enspace Generate exactly six distinct, well-grounded Yes/No questions per image, preferably with an equal number of ``Yes'' and ``No'' correct answers. Each question must be meaningful, unambiguous, and directly verifiable.

\noindent\textbullet\enspace Do not generate multiple questions that test essentially the same underlying visual fact, even if they are phrased differently.

\medskip
\noindent\textbf{3. Output Format}

Output each item in the following format:

\noindent\textbf{Question:} \ldots

\noindent\textbf{Type:} \ldots

\noindent\textbf{Correct Answer:} \ldots

\noindent\textbf{Incorrect Answer:} \ldots

\endgroup

\end{tcolorbox}

\caption{
    \textbf{Prompt for Original-Only Yes/No question generation.}
    The question generator uses only the original image to formulate questions that can be answered with either Yes or No and are challenging for a vision-language model.
}
\label{fig:prompt-original-only-yes-no}

\end{figure*}


\begin{figure*}[t]
\centering

\begin{tcolorbox}[
    colback=blue!3,
    colframe=blue!45!black,
    boxrule=0.7pt,
    arc=3pt,
    width=0.97\textwidth
]

\noindent
{\textbf{\color{blue!60!black} Prompt (SI-Guided, Two-Choice MCQ)}}\\[6pt]

\begingroup
\small
\ttfamily
\setlength{\parindent}{0pt}
\setlength{\parskip}{4pt}
\renewcommand{\baselinestretch}{0.95}\selectfont

You are given two images. Generate visual questions based on the discrepancies between the two images.

\medskip
\noindent\textbf{1. General Requirements}

\noindent\textbullet\enspace Each question must have a deterministic, unambiguous answer expressible as a single word or short phrase for each image.

\noindent\textbullet\enspace The answer must be fully and directly verifiable from each image alone.

\noindent\textbullet\enspace Judge each image independently. The answer for each image must be determinable from that image alone, rather than being true only in a relative or comparative sense with respect to the other image.

\noindent\textbullet\enspace The answers for the two images must be meaningfully different.

\noindent\textbullet\enspace Neither answer may express nonexistence (e.g., ``none,'' ``nothing,'' ``nobody'').

\noindent\textbullet\enspace The second image is AI-generated and may contain artifacts such as distortions, broken structures, malformed shapes, or deformed objects. Do not generate questions based on these artifacts. Interpret its intended semantic content rather than exploiting generation artifacts.

\medskip
\noindent\textbf{2. Question Selection}

\noindent\textbullet\enspace Question types may include, but are not limited to, viewpoint, visibility, position, orientation, type/class, state, expression, posture, action, material, appearance, spatial relationships (e.g., above/below, inside/outside, in front of/behind), physical relationships (e.g., touching, attached to, resting on, hanging from, inserted into), and interactions (e.g., holding, riding, wearing, pushing, pulling, swinging).

\noindent\textbullet\enspace Encourage diversity across meaningful question types, but do not force category coverage. Generate a type only when it is naturally and clearly supported by the images.

\noindent\textbullet\enspace Do not ask questions involving text/OCR, color, counting, left--right discrimination, or image shape.

\noindent\textbullet\enspace Generate exactly six distinct, well-grounded questions per image pair that cannot be answered with Yes or No. Each question must be meaningful, unambiguous, and directly verifiable from the images.

\noindent\textbullet\enspace Do not generate multiple questions that test essentially the same underlying visual fact, even if they are phrased differently.

\noindent\textbullet\enspace Do not ask questions whose difficulty comes from complex visual reasoning, ambiguous wording, or obscure knowledge.

\medskip
\noindent\textbf{3. Output Format}

Output each item in the following format:

\noindent\textbf{Question:} \ldots

\noindent\textbf{Type:} \ldots

\noindent\textbf{Image 1 Answer:} \ldots

\noindent\textbf{Image 2 Answer:} \ldots

\endgroup

\end{tcolorbox}

\caption{
    \textbf{Prompt for SI-Guided two-choice MCQ generation.}
    The generator identifies discrepancies between the original image and its self-interpretation image and formulates questions with different answers for the two images, each a single word or short phrase.
}
\label{fig:prompt-si-guided-mcq}

\end{figure*}


\begin{figure*}[t]
\centering

\begin{tcolorbox}[
    colback=blue!3,
    colframe=blue!45!black,
    boxrule=0.7pt,
    arc=3pt,
    width=0.97\textwidth
]

\noindent
{\textbf{\color{blue!60!black} Prompt (Original-Only, Two-Choice MCQ)}}\\[6pt]

\begingroup
\small
\ttfamily
\setlength{\parindent}{0pt}
\setlength{\parskip}{4pt}
\renewcommand{\baselinestretch}{0.95}\selectfont

You are given one image. Generate natural VQA questions about the image whose correct answers are clearly supported by it and are challenging for a vision-language model.

\medskip
\noindent\textbf{1. General Requirements}

\noindent\textbullet\enspace Each question must have a deterministic, unambiguous answer expressible as a single word or short phrase.

\noindent\textbullet\enspace The answer must be fully and directly verifiable from the image alone.

\noindent\textbullet\enspace Provide one correct answer and one plausible but clearly incorrect alternative for each question. The wrong answer must not be a synonym or another valid answer.

\noindent\textbullet\enspace Neither answer option may express nonexistence (e.g., ``none,'' ``nothing,'' ``nobody'').

\noindent\textbullet\enspace Difficulty should come from accurately perceiving visual content rather than complex visual reasoning, ambiguous wording, or obscure knowledge.

\medskip
\noindent\textbf{2. Question Selection}

\noindent\textbullet\enspace Question types may include, but are not limited to, viewpoint, visibility, position, orientation, type/class, state, expression, posture, action, material, appearance, spatial relationships (e.g., above/below, inside/outside, in front of/behind), physical relationships (e.g., touching, attached to, resting on, hanging from, inserted into), and interactions (e.g., holding, riding, wearing, pushing, pulling, swinging).

\noindent\textbullet\enspace Encourage diversity across meaningful question types, but do not force category coverage. Generate a type only when it is naturally and clearly supported by the image.

\noindent\textbullet\enspace Do not ask questions involving text/OCR, color, counting, left--right discrimination, or image shape.

\noindent\textbullet\enspace Generate exactly six distinct, well-grounded questions per image that cannot be answered with Yes or No. Each question must be meaningful, unambiguous, and directly verifiable.

\noindent\textbullet\enspace Do not generate multiple questions that test essentially the same underlying visual fact, even if they are phrased differently.

\medskip
\noindent\textbf{3. Output Format}

Output each item in the following format:

\noindent\textbf{Question:} \ldots

\noindent\textbf{Type:} \ldots

\noindent\textbf{Correct Answer:} \ldots

\noindent\textbf{Incorrect Answer:} \ldots

\endgroup

\end{tcolorbox}

\caption{
    \textbf{Prompt for Original-Only two-choice MCQ generation.}
    The generator uses only the original image and formulates questions that are challenging for a vision-language model, with a correct answer and a plausible incorrect alternative, each a single word or short phrase.
}
\label{fig:prompt-original-only-mcq}

\end{figure*}

\begin{figure*}[t]
\centering

\begin{tcolorbox}[
    colback=blue!3,
    colframe=blue!45!black,
    boxrule=0.7pt,
    arc=3pt,
    width=0.97\textwidth
]

\noindent
{\textbf{\color{blue!60!black} Prompt (Open-Ended Answer Evaluation)}}\\[6pt]

\begingroup
\small
\ttfamily
\setlength{\parindent}{0pt}
\setlength{\parskip}{4pt}
\renewcommand{\baselinestretch}{0.95}\selectfont

You are tasked with evaluating the correctness of an answer to an open-ended visual question.

You are given a question, a reference\_answer, and a candidate\_answer.

\medskip

Return correct=true if the candidate answer conveys the same meaning as the reference answer and correctly addresses the question.

Accept synonyms, paraphrases, grammatical variations, and answers expressed within longer sentences.

Reject answers that negate or contradict the reference, present unresolved alternatives, refuse to answer, or fail to address the question.

Additional explanations are acceptable unless they contradict the answer.

\medskip

Return JSON only, with "correct" set to either true or false and "reason" containing one brief sentence explaining the decision.

\endgroup

\end{tcolorbox}

\caption{
    \textbf{Prompt for open-ended answer evaluation.}
    GPT-6-Luna judges whether a candidate answer is semantically consistent with the reference answer, allowing equivalent wording without requiring exact matching.
}
\label{fig:prompt-open-ended-evaluation}
\end{figure*}

\begin{figure*}[t]
\centering

\begin{tcolorbox}[
    colback=blue!3,
    colframe=blue!45!black,
    boxrule=0.7pt,
    arc=3pt,
    width=0.97\textwidth
]

\noindent
{\textbf{\color{blue!60!black} Prompt (Failure Overlap Assessment)}}\\[6pt]

\begingroup
\small
\ttfamily
\setlength{\parindent}{0pt}
\setlength{\parskip}{4pt}
\renewcommand{\baselinestretch}{0.95}\selectfont

You are given two independently generated lists of visual questions about the same image, along with their ground-truth answers. You do not see the image.

For each pair of questions (one from each list), determine whether they test the same underlying visual fact.

\medskip

\noindent\textbf{Same:}
The questions test the same property or relation of the same entity, such that the answer to one determines the other. Paraphrases and opposite phrasings count as ``same'' (e.g., ``Is the bench empty?'' vs. ``Is someone sitting on the bench?'').

\noindent\textbf{Different:}
The questions test different facts, even if they concern the same object (e.g., the orientation vs. shape of a spoon handle).

\medskip

Use the ground-truth answers only to check consistency.

\medskip

Return JSON only, where "a" refers to an Original-Only question (A0, A1, ...)
and "b" refers to an SI-Guided question (B0, B1, ...).
The "label" must be either "same" or "different".

\{
  "pairs": [
    \{
      "a": "A0",
      "b": "B0",
      "label": "same",
      "reason": "One short sentence."
    \}
  ]
\}

Include every pair across the two lists exactly once.

\endgroup

\end{tcolorbox}

\caption{
    \textbf{Prompt for failure overlap assessment.}
    GPT-6-Astra identifies overlapping failures between SI-Guided and Original-Only based on their questions and ground-truth answers, without access to the image.
}
\label{fig:prompt-failure-overlap}

\end{figure*}

\begin{figure*}[t]
\centering

\begin{tcolorbox}[
    colback=blue!3,
    colframe=blue!45!black,
    boxrule=0.7pt,
    arc=3pt,
    width=0.97\textwidth
]

\noindent
{\textbf{\color{blue!60!black} Prompt (Visual Capability Classification)}}\\[6pt]

\begingroup
\small
\ttfamily
\setlength{\parindent}{0pt}
\setlength{\parskip}{4pt}
\renewcommand{\baselinestretch}{0.95}\selectfont

You are given a visual question and its answer, but no image.

Consider both the question and the answer. Choose the single
category that best represents the primary visual capability
required to answer the question correctly.

Focus on what visual ability the model would most need in
order to solve the question, rather than the type of entity
being discussed or the surface form of the answer.

If answering the question may involve multiple visual
abilities, choose the most essential and directly required
capability---the one whose failure would most directly
prevent the question from being answered correctly.

The category descriptions below define the general visual
capability associated with each category. Any examples or
listed properties are illustrative rather than exhaustive.

\medskip
\noindent\textbf{Viewpoint:}
Recognizing the perspective from which the scene or an
entity is viewed.

\noindent\textbf{Existence/Visibility:}
Determining whether a specified entity is present in the
image, or whether and to what extent a specified entity
or part is visually observable, including whether it is
visible, hidden, or occluded.

\noindent\textbf{Spatial:}
Determining the absolute position of an entity within the image
or its spatial relationship to other entities.

\noindent\textbf{Orientation:}
Determining the direction an entity faces, points,
or is aligned.

\noindent\textbf{State:}
Determining the current condition, operational status,
or temporary configuration of an entity, such as open,
closed, damaged, intact, full, empty, on, or off.

\noindent\textbf{Expression:}
Recognizing the facial expression or emotion displayed
by a person or animal.

\noindent\textbf{Posture/Action:}
Recognizing the bodily pose, stance, movement, 
or action of an entity without involving interaction with another entity.

\noindent\textbf{Interaction:}
Recognizing an action, physical engagement, or functional
relationship connecting two or more entities.

\noindent\textbf{Material:}
Recognizing the substance an entity is made of.

\noindent\textbf{Appearance:}
Recognizing relatively static visual properties such as shape, size, texture, pattern, style, structural composition, or depicted content, including the presence or absence of constituent components.

\medskip
Output only the selected category name, without any
additional explanation.

\endgroup

\end{tcolorbox}

\caption{
    \textbf{Prompt for visual capability classification.}
    GPT-6-Astra classifies each question based on its primary required visual capability, using only the question--answer pair without access to the image.
}
\label{fig:prompt-classification}

\end{figure*}


\begin{figure*}[t]
\centering

\begin{tcolorbox}[
    colback=blue!3,
    colframe=blue!45!black,
    boxrule=0.7pt,
    arc=3pt,
    width=0.97\textwidth
]

\noindent
{\textbf{\color{blue!60!black} Prompt (Blur-Guided, Yes/No)}}\\[6pt]

\begingroup
\small
\ttfamily
\setlength{\parindent}{0pt}
\setlength{\parskip}{4pt}
\renewcommand{\baselinestretch}{0.95}\selectfont

You are given two images: Image 1 is the original image, and Image 2 is a blurred version of Image 1. Generate natural VQA questions whose correct answers are clearly supported by Image 1 but not sufficiently supported by Image 2.

\medskip
\noindent\textbf{1. General Requirements}

\noindent\textbullet\enspace Every question must be a yes/no question, with a deterministic, unambiguous answer of exactly Yes or No for Image 1.

\noindent\textbullet\enspace The answer must be fully and directly verifiable from Image 1 alone.

\noindent\textbullet\enspace Judge each image independently. Do not infer visual facts about one image from the other.

\noindent\textbullet\enspace Image 2 must either lack sufficient visual evidence to support the correct answer or clearly support a different answer.

\noindent\textbullet\enspace The second image is blurred by image processing. Do not generate questions about the blur itself.

\medskip
\noindent\textbf{2. Question Selection}

\noindent\textbullet\enspace Question types may include, but are not limited to, viewpoint, visibility, position, orientation, type/class, state, expression, posture, action, material, appearance, spatial relationships (e.g., above/below, inside/outside, in front of/behind), physical relationships (e.g., touching, attached to, resting on, hanging from, inserted into), and interactions (e.g., holding, riding, wearing, pushing, pulling, swinging).

\noindent\textbullet\enspace Encourage diversity across meaningful question types, but do not force category coverage. Generate a type only when it is naturally and clearly supported by the images.

\noindent\textbullet\enspace Do not ask questions involving text/OCR, color, counting, left--right discrimination, or image shape.

\noindent\textbullet\enspace Generate exactly six distinct, well-grounded Yes/No questions per image pair, preferably with an equal number of ``Yes'' and ``No'' answers for Image 1.

\noindent\textbullet\enspace Do not generate multiple questions that test essentially the same underlying visual fact, even if they are phrased differently.

\noindent\textbullet\enspace Do not ask questions whose difficulty comes from complex visual reasoning, ambiguous wording, or obscure knowledge.

\medskip
\noindent\textbf{3. Output Format}

Output each item in the following format:

\noindent\textbf{Question:} \ldots

\noindent\textbf{Type:} \ldots

\noindent\textbf{Image 1 Answer:} \ldots

\endgroup

\end{tcolorbox}

\caption{
    \textbf{Prompt for Blur-Guided Yes/No question generation.}
    The generator uses the original image and its Gaussian-blurred version to formulate questions whose answers are supported by the original image but not sufficiently supported by the blurred image.
}
\label{fig:prompt-blur-guided}

\end{figure*}


\begin{figure*}[t]
\centering

\begin{tcolorbox}[
    colback=blue!3,
    colframe=blue!45!black,
    boxrule=0.7pt,
    arc=3pt,
    width=0.97\textwidth
]

\noindent
{\textbf{\color{blue!60!black} Prompt (Blur-Guided, Two-Choice MCQ)}}\\[6pt]

\begingroup
\small
\ttfamily
\setlength{\parindent}{0pt}
\setlength{\parskip}{4pt}
\renewcommand{\baselinestretch}{0.95}\selectfont

You are given two images: Image 1 is the original image, and Image 2 is a blurred version of Image 1. Generate natural VQA questions about Image 1 whose correct answers are clearly supported by Image 1 but not sufficiently supported by Image 2.

\medskip
\noindent\textbf{1. General Requirements}

\noindent\textbullet\enspace Each question must have a deterministic, unambiguous answer expressible as a single word or short phrase for Image 1.

\noindent\textbullet\enspace The answer must be fully and directly verifiable from Image 1 alone.

\noindent\textbullet\enspace Judge each image independently. The answer for Image 1 must be determinable from Image 1 alone. Image 2 may lack sufficient evidence to determine the answer. Do not infer visual facts about one image from the other.

\noindent\textbullet\enspace Image 2 must either lack sufficient visual evidence to support the correct answer or clearly support a different answer.

\noindent\textbullet\enspace The second image is blurred by image processing. Do not generate questions about the blur itself.

\noindent\textbullet\enspace Provide one correct answer for Image 1 and one plausible but clearly incorrect alternative. The wrong answer must not be a synonym or another valid answer.

\noindent\textbullet\enspace Neither answer option may express nonexistence (e.g., ``none,'' ``nothing,'' ``nobody'').

\noindent\textbullet\enspace The incorrect alternative is a distractor for Image 1. Do not treat it as an answer for Image 2 or require an answer for Image 2.

\medskip
\noindent\textbf{2. Question Selection}

\noindent\textbullet\enspace Question types may include, but are not limited to, viewpoint, visibility, position, orientation, type/class, state, expression, posture, action, material, appearance, spatial relationships (e.g., above/below, inside/outside, in front of/behind), physical relationships (e.g., touching, attached to, resting on, hanging from, inserted into), and interactions (e.g., holding, riding, wearing, pushing, pulling, swinging).

\noindent\textbullet\enspace Encourage diversity across meaningful question types, but do not force category coverage. Generate a type only when it is naturally and clearly supported by the images.

\noindent\textbullet\enspace Do not ask questions involving text/OCR, color, counting, left--right discrimination, or image shape.

\noindent\textbullet\enspace Generate exactly six distinct, well-grounded questions per image pair that cannot be answered with Yes or No. Each question must be meaningful, unambiguous, and directly verifiable from Image 1.

\noindent\textbullet\enspace Do not generate multiple questions that test essentially the same underlying visual fact, even if they are phrased differently.

\noindent\textbullet\enspace Do not ask questions whose difficulty comes from complex visual reasoning, ambiguous wording, or obscure knowledge.

\medskip
\noindent\textbf{3. Output Format}

Output each item in the following format:

\noindent\textbf{Question:} \ldots

\noindent\textbf{Type:} \ldots

\noindent\textbf{Image 1 Answer:} \ldots

\noindent\textbf{Plausible Incorrect Answer:} \ldots

\endgroup

\end{tcolorbox}

\caption{
    \textbf{Prompt for Blur-Guided two-choice MCQ generation.}
    The generator uses the original image and its Gaussian-blurred version to formulate questions whose correct answers are supported by the original image but not sufficiently supported by the blurred image.
}
\label{fig:prompt-blur-guided-mcq}

\end{figure*}


\end{document}